\documentclass[10pt,twocolumn,letterpaper]{article}

\usepackage[pagenumbers]{cvpr}

\usepackage{cuted} %

\usepackage{currfile} %

\usepackage{caption} %
\providecommand{\mref}[1]{\ref{#1}}

\definecolor{cvprblue}{rgb}{0.21,0.49,0.74}
\usepackage[pagebackref,breaklinks,colorlinks,allcolors=cvprblue]{hyperref}

\title{DressFlow: Unifying Geometry and Motion \\ for Dynamic Garment Reconstruction}

\author{Haoran Wei\quad Wencheng Han\quad Zhongying Qiu\quad Jianfei Yang\quad Jianbing Shen\\
{\small SKL-IOTSC, University of Macau\quad{\tt haoran.wei1998@gmail.com}}}

\makeatletter\patchcmd{\@maketitle}{\vspace*{12pt}}{\vspace*{3.6pt}}{}{}\makeatother

\begin{document}

\maketitle
\begin{strip}
\centering
\raisebox{0pt}[\dimexpr\height-6mm\relax]{\includegraphics[width=\linewidth]{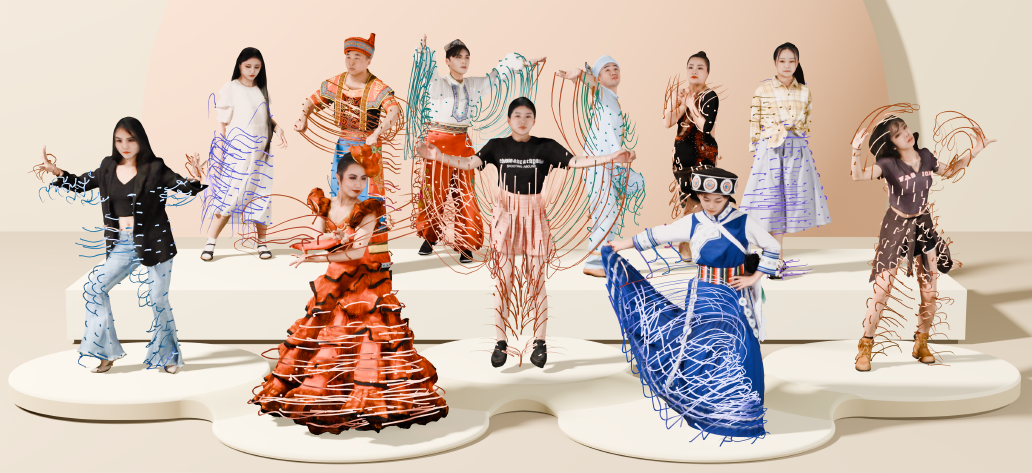}}%
\captionsetup{hypcap=false}
\vspace{-7mm}
\captionof{figure}{DressFlow takes multi-view videos of dynamic loose garments as input and jointly recovers detailed surfaces and dense 3D motion. It treats geometry and motion as two descriptions of one deforming surface: motion carries surface detail and material identity across frames, and identity in turn constrains motion.}
\captionsetup{hypcap=true}
\label{fig:teaser}%
\vspace{-1mm}
\end{strip}

\begin{abstract}
Real-world garment motion data is essential for dynamics modeling, physical parameter estimation, and surface tracking evaluation, yet existing capture datasets mainly provide per-frame textures without accurate geometry and dense cross-frame motion annotations.
Jointly recovering detailed geometry and temporally coherent 3D motion remains challenging, as complex deformations and changing visibility hinder surface reconstruction and obscure material correspondence.
We present DressFlow, which views geometry and motion as two descriptions of the same deforming surface.
It jointly recovers both from multi-view videos by alternating surface reconstruction and motion estimation under transport-consistency constraints.
To support this process, our detail- and identity-augmented temporal representation, DIA-SLAT, combines latent geometry priors, observation-driven detail features, and surface material coordinates.
Within this representation, historical geometry is propagated along the estimated motion and updated by current observations, while material identity is carried over to the surface re-decoded each frame to maintain a long-range identity reference.
Identity-guided 2D--3D co-refinement, in turn, uses observation-based identity predictions to filter 2D correspondences and this reference to constrain 3D motion.
Extensive evaluations demonstrate SOTA performance in geometry reconstruction and motion estimation.
Using DressFlow, we are building a large real-world garment geometry--motion dataset with detailed surfaces and dense cross-frame motion annotations at about 3~min/frame for garment dynamics modeling.
Project page: \url{https://wei-haoran.github.io/DressFlow/}
\end{abstract}

\vspace{-3mm}
\section{Introduction}\label{sec:intro}

Real-world garment motion data are important for analyzing cloth deformation, training garment dynamics models, and evaluating surface tracking.
Garment modeling methods~\cite{santesteban2022snug,bertiche2022neural,grigorev2023hood} rely heavily on simulated data~\cite{bertiche2020cloth3d,zou2023cloth4d,korosteleva2024garmentcodedata}, despite a persistent simulation-to-reality gap.
Recent real-capture datasets such as 4D-DRESS~\cite{wang20244d} provide high-quality textures and semantic annotations, advancing the study of real garment shape.
However, they mainly record per-frame shapes and lack dense annotations of how individual cloth points move across frames.
For loose garments, large non-rigid deformations and frequent self-occlusions make it difficult to turn these shape records into surface sequences that can be tracked over time~\cite{pons2017clothcap,zheng2025gaustar}.
{What is missing is not simply more per-frame meshes, but real geometry--motion data linking detailed surfaces to cloth motion.}
Such data can provide supervision and evaluation grounded in real motion for garment dynamics prediction~\cite{grigorev2023hood}, along with observational constraints for cloth parameter estimation and simulation calibration~\cite{zheng2024physavatar,rong2025gaussian}.
This extends visual capture from recording garment shape to studying real garment dynamics.

To address this need, we focus on the joint recovery of detailed dynamic garment surfaces and dense 3D motion from real multi-view videos.
This task poses two interrelated challenges.
{First, detailed, continuous surfaces must be recovered accurately and efficiently under complex deformation and changing visibility.}
Current observations may leave local shape ambiguous, while simply propagating historical geometry can miss newly emerging details.
Reconstruction must therefore propagate historical structure along inter-frame motion as a prior for the current frame and update the surface using current observations~\cite{zheng2025gaustar,ebbed2026moangelo}.
{Second, accurate, temporally smooth geometry alone does not guarantee that motion links the same cloth points across frames.}
Similar wrinkles and occlusions can make correspondences ambiguous, causing trajectory drift or identity swaps.
Even small inter-frame errors can accumulate into severe long-range errors.

Our core idea is to view geometry and motion as two descriptions of the same deforming cloth surface: geometry describes its instantaneous configuration, while motion specifies the deformation map between adjacent configurations.
The two constrain each other through transport consistency: motion should map cloth points from the current surface onto the next while preserving their material identity.
Accordingly, we propose DressFlow, a sequential framework that maintains a per-frame state $\mathbf S^t$ containing geometry and material identity and alternates between estimating states and inter-frame motion.
To accommodate previously missed structures, we allow a different mesh discretization at each frame rather than restricting reconstruction to vertex deformations of an existing mesh.

To support this joint geometry--motion recovery, we introduce DIA-SLAT, a detail- and identity-augmented temporal representation.
We build on SLAT~\cite{xiang2025trellis} because its spatially localized geometry latents support motion-guided propagation of historical structure, while its pre-trained decoder provides a geometric prior for re-extracting the surface at each frame without requiring a fixed mesh discretization.
We augment this representation with observation-driven detail features to capture local wrinkles and maintain material coordinates on the decoded surface to identify cloth points across frames without relying on shared mesh vertex indices.
Historical geometry is propagated along the estimated motion as a structural prior, then corrected and enriched with details from current observations.
Material coordinates, in contrast, are inherited along the motion onto the updated surface; geometry updates do not redefine the identities they encode.
This lets the surface adapt to current observations while preserving a cross-frame material-identity reference for motion estimation.

Building on this identity reference, we introduce identity-guided 2D--3D co-refinement.
2D tracking~\cite{lu2026track4world} and multi-view geometry provide observational constraints on 3D motion.
In turn, we use identity predictions from current observations to check, on the 3D surface, whether each 2D correspondence links the same cloth point.
We further impose material-identity consistency regularization on 3D motion using the long-range reference maintained in historical states.
Material identity thus constrains which cloth points the motion links, while the refined motion carries these identities onto the next surface.

Using this pipeline, we build the first large-scale real-world dataset of loose-garment surfaces with per-frame meshes and dense 3D motion from DNA-Rendering~\cite{cheng2023dna} and MVHumanNet~\cite{xiong2024mvhumannet} at about 3~min/frame. It currently contains 600+ clips of about 50 frames each and continues to grow; a video demo is in the supplement.

Our main contributions are:
\begin{itemize}\setlength{\itemsep}{0pt plus 1pt}%
\item We propose DressFlow, a sequential framework that alternates between surface-state and inter-frame motion estimation under transport-consistency constraints to jointly recover detailed garment surfaces and dense 3D motion from real multi-view videos.

\item We introduce DIA-SLAT, a temporal representation combining geometry latents, observation-driven detail features, and surface material coordinates for motion-guided geometry reuse, detail recovery, and consistent cross-frame material identity.

\item We propose identity-guided 2D--3D co-refinement, using observation-based identity predictions to filter 2D correspondences and a long-range identity reference to regularize 3D motion.

\item We build a growing real-world garment geometry--motion dataset with 600+ clips (50+ frames each) to support garment dynamics learning and surface tracking.
\end{itemize}

\section{Related Work}\label{sec:related}

\noindent\textbf{Dynamic surface reconstruction.}
Implicit~\cite{wang2021neus,li2023neuralangelo} and Gaussian-based~\cite{guedon2024sugar,huang20242d,chen2025pgsr} methods, including their sequential extensions~\cite{wang2023neus2,chen2025atgs}, recover detailed per-frame geometry.
SLAT~\cite{xiang2025trellis} encodes 3D structure as sparse voxel latents and supports 3D and 4D generation~\cite{xiang2026native,sun2026morphany3d,chen2025v2m4,li2025ss4d}.
Other methods deform shared structures, including reference models in dynamic fusion~\cite{newcombe2015dynamicfusion}, canonical-space representations~\cite{park2021nerfies,wu20244dgs,yang2024deformable3dgs,zhang2025d2dgs}, and dynamic meshes~\cite{liu2024dynamic,ma2025mags,kim2026dysurface}.
For clothed humans, body models~\cite{loper2015smpl,pavlakos2019expressive} struggle to represent loose cloth far from the body, motivating garment layers or deformable bodies~\cite{guo2024reloo,tan2025dressrecon}, canonical Gaussians~\cite{seqavatar}, or single meshes and personalized templates~\cite{bradley2008markerless,pons2017clothcap,zheng2024physavatar,rong2025gaussian,lee2025mpmavatar}.
Shared structures promote temporal consistency, but fixed templates can limit adaptation to local structural changes.
Fusion4D~\cite{dou2016fusion4d}, GauSTAR~\cite{zheng2025gaustar}, MoAngelo~\cite{ebbed2026moangelo}, and TaoGS~\cite{jiang2025taogs} address this by updating reference models or surfaces, or adding primitives.
Real-capture datasets~\cite{wang20244d,armando20234dhumanoutfit,cheng2023dna,xiong2024mvhumannet} record dynamic appearance and shape, but dense cross-frame cloth correspondence still typically relies on template registration~\cite{guo2024diffusion} or printed patterns~\cite{halimi2022pattern}.

\noindent\textbf{Dense motion estimation.}
Optical flow~\cite{teed2020raft}, 2D~\cite{doersch2023tapir,karaev2024cotracker,karaev2025cotracker3}, 3D~\cite{ngo2024delta,zhang2025tapip3d,xiao2025spatialtrackerv2}, and multi-view~\cite{rajivc2025multi,koo2026mvtap} point trackers, as well as feed-forward 4D models~\cite{feng2025st4rtrack,lu2026track4world,zhang2026d4rt,sucar2026vdpm,karhade2026any4d,jeon2026point4d}, estimate motion from image sequences.
A learned verifier~\cite{aydemir2026verifier} evaluates tracks for pseudo-label selection.
However, similar wrinkles and occlusions reduce the reliability of image correspondences, and these methods generally lack explicit per-frame surfaces with material identity.
Geometry and motion can also be estimated jointly~\cite{pons2007multi}.
Dynamic 3D Gaussians~\cite{luiten2024dynamic}, TrackerSplat~\cite{yin2025trackersplat}, and TagSplat~\cite{guo2026tagsplat} model motion as trajectories of shared geometric primitives, but consistent indices do not guarantee that each primitive follows the same material point.
4DSurf~\cite{wu20264dsurf} uses SDF flow~\cite{mao2024neural} to make Gaussian motion conform to the surface, but an evolving SDF constrains only normal motion and cannot alone determine tangential material motion.
DressFlow instead re-decodes each frame's surface from observations, carries material identity onto the updated surface, and uses identity consistency to assess and constrain 3D motion.

\section{Method}\label{sec:method}

\subsection{Overview and Problem Formulation}\label{sec:overview}

Given multi-view observations $\{I^t\}$, we jointly recover detailed explicit meshes $\{\mathcal M^t\}$ and dense, temporally coherent 3D motion fields $\{\mathbf F^{t\to t+1}\}$ linking material points across adjacent frames.
We allow different mesh discretizations across frames to accommodate newly observed or previously unrecovered geometry, without assuming shared vertex indices.

Our \textbf{core idea} is to view geometry and motion as two descriptions of the same deforming surface, coupled through \textbf{transport consistency}: motion should map cloth points onto the next surface while preserving their material identity.
To support this coupling, we adopt \textbf{DIA-SLAT}, a detail- and identity-augmented temporal representation whose per-frame state $\mathbf S^t$ carries both geometry and material identity (Sec.~\ref{sec:diaslat}).
Geometry-identity co-propagation (Sec.~\ref{sec:propagation}) transports historical features along the estimated motion to reduce ambiguity under changing visibility, then updates them from current observations to correct the shape and recover new details.
Material coordinates, in contrast, are inherited along the motion onto the updated surface without redefining the identities they encode.

\begin{figure*}[t]
  \centering
  \includegraphics[width=.95\linewidth]{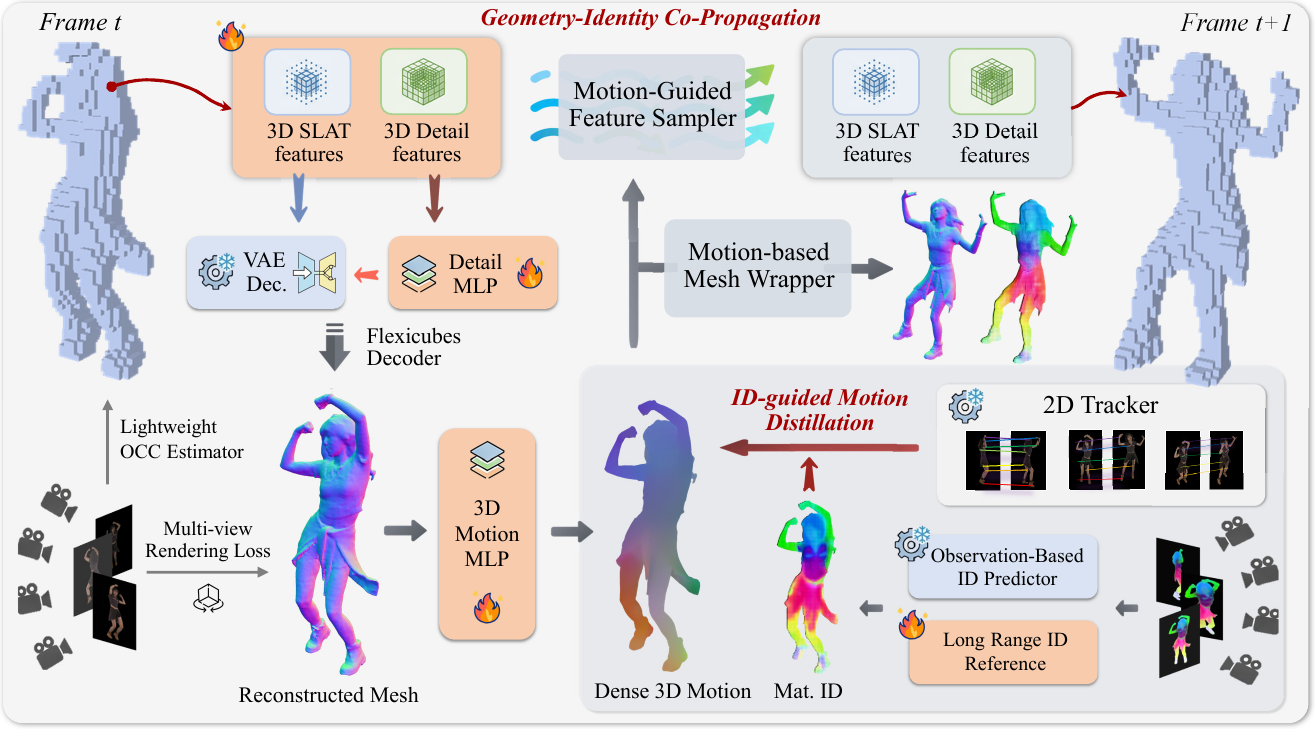}
  \vspace{-2mm}
  \caption{\textbf{Overview of DressFlow.} We formulate tracked dynamic garment reconstruction as a sequential state estimation problem. The pipeline has three core components: (1) the DIA-SLAT representation, which extracts high-fidelity explicit meshes with auxiliary detail feature injection; (2) geometry-identity co-propagation, which updates geometry from observations and inherits identity along the motion; and (3) identity-guided 2D-3D co-refinement, which uses identity to test and constrain the motion estimated from 2D tracking and multi-view geometry. These components are tightly integrated in an alternating sequential optimization framework.}
  \label{fig:overview}
\end{figure*}

The updated surface, in turn, constrains motion, but geometric agreement alone cannot determine which cloth points correspond.
We therefore use identity-guided 2D--3D co-refinement (Sec.~\ref{sec:refinement}), in which observation-based identity predictions filter 2D correspondences and a long-range identity reference constrains 3D motion.
The refined motion then carries material coordinates onto the updated surface, completing the state update.
These coupled updates proceed frame by frame through alternating sequential optimization (Sec.~\ref{sec:optimization}); Fig.~\ref{fig:overview} summarizes the pipeline.

\subsection{DIA-SLAT: A SLAT-Based Joint\texorpdfstring{\protect\newline}{ }Geometry-Identity State}\label{sec:diaslat}

The state must support both cross-frame reuse and ob\-servation-driven updates of geometry, and it must preserve material identity on surfaces reconstructed frame by frame.
To this end, we propose \textbf{DIA-SLAT} (Detail- and Identity-Augmented SLAT), which builds on the SLAT geometry representation to maintain a per-frame state carrying both detailed geometry and material identity.
Geometry latents retain reusable structural information and observation-driven detail features add local wrinkles, while material identity is maintained as explicit material coordinates attached to the decoded surface and inherited along the motion.

With SLAT, the structured latent representation of TRELLIS~\cite{xiang2025trellis}, geometry is represented not by a mesh but by latents $\{\mathbf z^t_j\}_{j\in\mathcal V^t}$ on the active voxel set $\mathcal V^t$ of frame $t$.
Each frame can thus use a different mesh discretization to accommodate new structures: a pre-trained, frozen decoder $\mathcal D$, which provides a local geometric prior, decodes the latents into FlexiCubes~\cite{shen2023flexible} parameters to extract an explicit mesh.
The latents, in turn, can be propagated along the motion to initialize the next frame's geometry, as this local representation is approximately translation-equivariant~\cite{zhou2025afldm}.

To add fine wrinkles that the pre-trained representation struggles to express, we introduce observation-driven detail features $\mathbf f^t_j$.
Through a lightweight trainable injection network with parameters $\theta$, they condition intermediate layers of the frozen decoder, adding local geometric detail while reusing the pre-trained structural prior.
With the voxel feature set $\mathcal Z^t=\{(\mathbf z^t_j,\mathbf f^t_j)\}_{j\in\mathcal V^t}$ and the injected decoder $\mathcal D_\theta$, the surface of frame $t$ is
\begin{equation}
\mathcal M^t
=
\mathcal D_{\theta^t}(\mathcal Z^t).
\end{equation}

To establish material correspondence between surfaces re-decoded at each frame, we maintain material coordinates $\boldsymbol\iota^t$ on the recovered surface, using the position of a cloth point at a reference time $t_0$ as its identity label.
Longer sequences are processed in segments, and $t_0$ is the first frame of the enclosing processing segment.
Material coordinates are stored at mesh vertices as an explicit surface attribute and inherited along the motion onto subsequent surfaces.
Labels defined by reference positions carry an explicit geometric metric: a coordinate residual is a Euclidean position difference in the reference configuration and can therefore measure identity consistency.
In summary, the state of frame $t$ is
\begin{equation}
\mathbf S^t
=
\big(
\mathcal Z^t,
\ \theta^t,
\ \boldsymbol\iota^t
\big).
\end{equation}

\subsection{Geometry-Identity Co-Propagation}\label{sec:propagation}

Geometry and material identity use the historical state differently: propagated geometry features give the current reconstruction an initialization that observations can correct, whereas material coordinates are inherited with the motion, and the identity they label is not redefined when the geometry is updated.

With the current observations alone, occluded or under-observed regions remain geometrically ambiguous, whereas directly extending the shape of the previous frame can hardly adapt to newly emerging wrinkles.
Denoting the motion estimate from frame $t$ to frame $t+1$ by $\mathbf F$, we propagate the geometry latents and detail features along this motion:
\begin{equation}
(\tilde{\mathbf z}^{t+1}_j,\tilde{\mathbf f}^{t+1}_j)
=
\mathcal W
\big(
\mathcal Z^t,
\ \mathbf F,
\ \mathbf x_j
\big),
\qquad j\in\mathcal V^{t+1},
\end{equation}
where $\mathbf x_j$ is the center of voxel $j$ and $\mathcal W$ is the propagation operator along the motion.
Then, initialized with the propagated features and the injection network parameters $\theta^t$ of the previous frame, we optimize the geometry latents, detail features, and injection network against the multi-view observations $I^{t+1}$ of the target frame, correcting the propagated shape and adding local details; the observation objective $\mathcal L_{\text{obs}}$ is given in Appendix~\ref{sec:app_geometry}.

Unlike geometry, which observations can correct, material coordinates are inherited along the motion as a surface attribute.
We denote them by $\boldsymbol\iota^t:\mathcal M^t\to\mathbb R^3$.
For a source surface point $\mathbf y\in\mathcal M^t$, the motion carries its material coordinates $\boldsymbol\iota^t(\mathbf y)$ to $\mathbf p_{\mathbf F}(\mathbf y)=\mathbf y+\mathbf F(\mathbf y)$.
On the target surface $\mathcal M^{t+1}$, interpolating the material coordinates carried by nearby landing points gives the per-frame inheritance candidate $\mathcal T_{\mathbf F}[\boldsymbol\iota^t]$.

Cross-frame correspondence within a processing segment can be estimated by matching material coordinates: a point $\mathbf y$ in frame $s$ corresponds to the surface point in frame $t$ whose material coordinates are closest to $\boldsymbol\iota^s(\mathbf y)$.
For regions not recovered earlier, which lack a direct inheritance source, we rely on local continuity and interpolate the material coordinates of neighboring inherited points to estimate their identity.

Per-frame inheritance accumulates association errors, so we also pass material coordinates directly along the long-range motion from the segment start to the current frame, forming a long-range identity reference that works together with per-frame inheritance to maintain identity.
Reliable inheritance of identity depends on correct motion association, and the continuously maintained material coordinates in turn provide a basis for testing cross-frame associations and constraining the motion.

\subsection{Identity-Guided 2D-3D Co-Refinement}\label{sec:refinement}

The 3D motion should not only agree with the target geometry but also link the same material point.
2D tracking is prone to mismatches at similar wrinkles, textureless regions, and occlusions, and geometric constraints such as silhouettes and normals usually cannot uniquely determine the tangential correspondence along the surface.
Even with matching geometry, the motion can therefore still link the wrong cloth point.

We use identity consistency to filter and constrain the motion, but this test cannot rely only on labels inherited along the motion under test, because a wrong association propagates the same label.
We therefore combine two sources of identity evidence: identity predicted from the current observations, mainly for filtering 2D correspondences, and an identity reference provided by the long-range motion, mainly for constraining the 3D motion.

The {observation-based identity predictor} $h_\psi$ combines multi-view appearance features~\cite{oquab2023dinov2} with positions relative to the body in the rest pose~\cite{pavlakos2019expressive} to estimate the material coordinates $\hat{\boldsymbol\iota}^t$ of surface points.
It is trained with the material coordinates recovered in the first few frames of each segment as supervision, is enabled only after training, and then stays fixed; its predictions are not written directly into the state.

We render the predictions into per-view identity maps $\hat{\boldsymbol\iota}_c^t$.
Let $\mathbf u_c(\mathbf q)$ be the tracked displacement of pixel $\mathbf q$ in view $c$ from frame $t$ to frame $t+1$.
For 2D correspondences with comparable identity predictions at both ends, we define the \textbf{reliability test}:
\begin{equation}
\chi_c(\mathbf q)
=
\mathbf 1\!\left[
\left\|
\hat{\boldsymbol\iota}_c^t(\mathbf q)
-
\hat{\boldsymbol\iota}_c^{t+1}
\!\big(\mathbf q+\mathbf u_c(\mathbf q)\big)
\right\|_2
\le\tau
\right],
\end{equation}
where $\tau$ is a threshold.
Correspondences that fail the test are excluded from the 2D tracking constraints.

Filtering removes obvious mismatches but cannot supply motion constraints in regions without reliable tracks.
We therefore introduce \textbf{material-identity consistency regularization}, which uses the long-range identity reference $\tilde{\boldsymbol\iota}^{t+1}$ as the main reference to constrain the identity inherited by a candidate motion $\mathbf F$:
\begin{equation}
\mathcal L_\iota(\mathbf F)
=
\frac{1}{|\mathcal Y|}
\sum_{\mathbf y\in\mathcal Y}
m(\mathbf y)\,
\rho\!\left(
\left\|
\mathcal T_{\mathbf F}[\boldsymbol\iota^t](\mathbf y)
-
\tilde{\boldsymbol\iota}^{t+1}(\mathbf y)
\right\|_2
\right),
\end{equation}
where $\mathcal Y$ is the set of sample points on the target surface $\mathcal M^{t+1}$, $m$ marks locations with a valid reference and motion landing-point coverage, and $\rho$ is a robust penalty; residuals are computed only at valid locations.
Tangential slip can change the material coordinates received at a target location even when it barely changes the geometry, so this term supplies correspondence constraints that geometric constraints can hardly provide.
During optimization, the geometry of both frames, the source material coordinates, and the identity reference stay fixed, and the identity residual acts on the motion update through the inheritance operator $\mathcal T_{\mathbf F}$, which is differentiable with respect to the motion.

The objective of motion refinement is
\begin{equation}
\mathcal E(\mathbf F)
=
\mathcal E_{\text{data}}(\mathbf F;\chi)
+
\lambda\,\mathcal L_\iota(\mathbf F),
\end{equation}
where $\mathcal E_{\text{data}}$ includes the 2D tracking constraints filtered by $\chi$, consistency with the observed silhouettes of the target frame and the normals of the reconstructed surface $\mathcal M^{t+1}$, terms such as smoothness, local rigidity~\cite{sorkine2007rigid,huang2021arapreg}, and body-fit priors, and an auxiliary constraint anchored on the identity predictions; $\lambda$ is the weight of the identity regularization.
A lightweight network predicts the motion as voxel displacements from the intermediate decoder features shared with the geometry, and spatial interpolation then forms a continuous displacement field.

\setcounter{dbltopnumber}{1}%
\begin{figure*}[t]
\centering
\includegraphics[width=.97\textwidth]{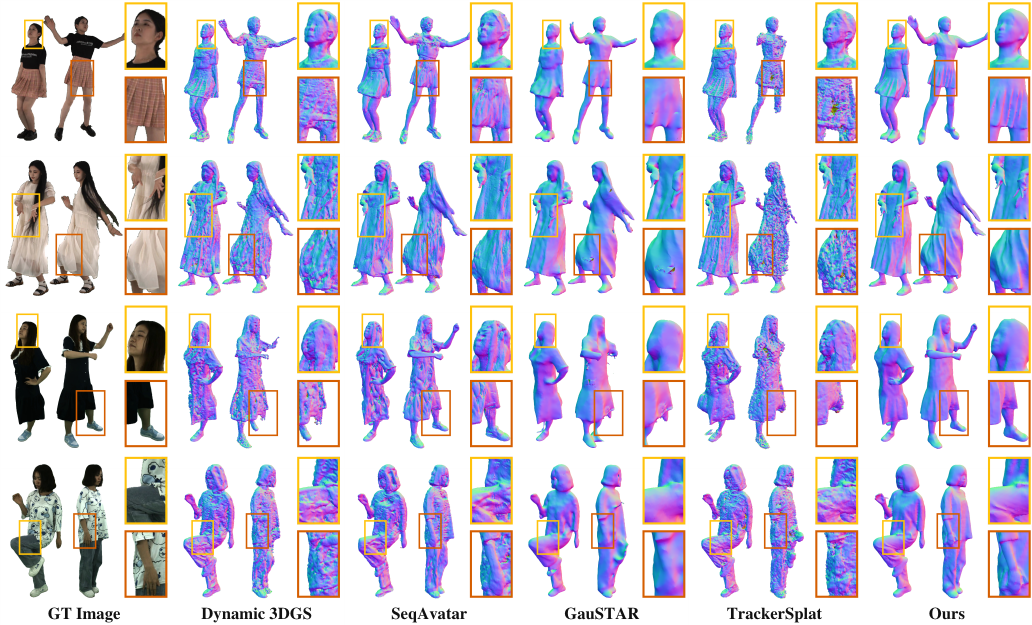}
\vspace{-2mm}
\caption{Reconstruction comparison on real data.}
\label{fig:sota_recon}
\vspace{-3mm}
\end{figure*}

\begin{figure*}[t]
\centering
\includegraphics[width=.92\textwidth]{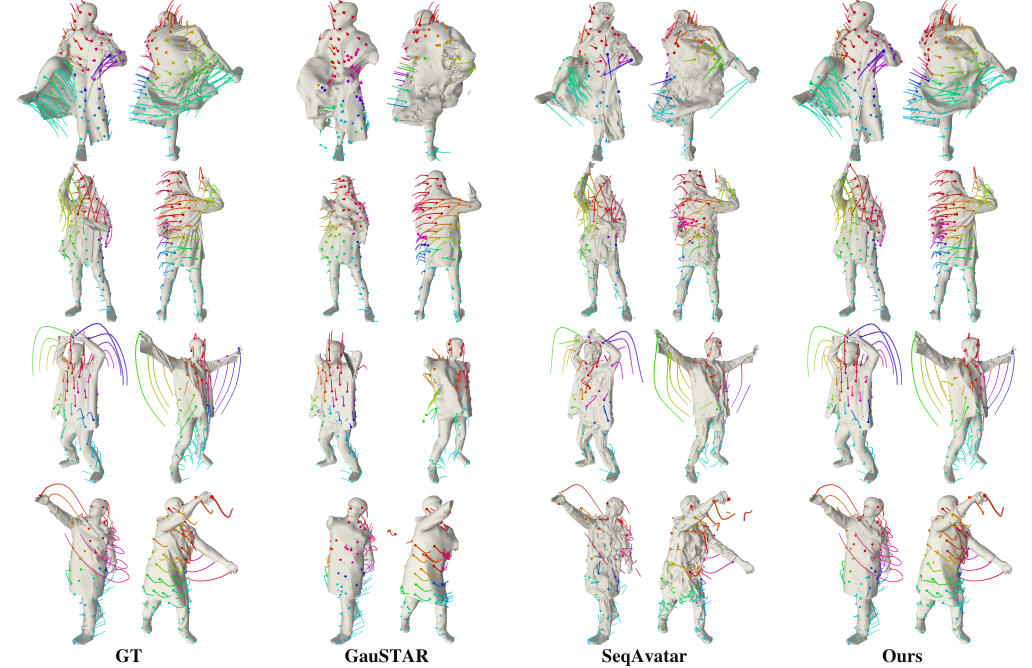}
\vspace{-3mm}
\caption{Long-range trajectories on loose-garment sequences of BEDLAM2. Each row is a sequence, and each method shows two frames.}
\label{fig:sota_bedlam}
\vspace{-3mm}
\end{figure*}

\subsection{Alternating Sequential Optimization}\label{sec:optimization}

The alternating estimation of state and motion rests on two complementary relations: the motion transports historical features to initialize geometry optimization, and the updated geometry and material identity constrain motion refinement.
The first frame $t_0$ of a segment is reconstructed with the observation objective $\mathcal L_{\text{obs}}$, and its material coordinates are initialized as $\boldsymbol\iota^{t_0}(\mathbf y)=\mathbf y$, where $\mathbf y\in\mathcal M^{t_0}$.

For adjacent frames $(t,t+1)$, we estimate a preliminary motion $\mathbf F^{\text{pre}}$ from the multi-view triangulation of 2D tracks~\cite{lu2026track4world} and motion priors.
Propagating the historical features along this motion gives $\tilde{\mathcal Z}^{t+1}$.
Starting from $(\tilde{\mathcal Z}^{t+1},\theta^t)$, we fix the motion and optimize the target geometry:
\begin{equation}
(\mathcal Z^{t+1},\theta^{t+1})
\leftarrow
\arg\min_{\mathcal Z,\theta}
\mathcal L_{\text{obs}}
\big(
\mathcal D_\theta(\mathcal Z);
I^{t+1}
\big).
\end{equation}

Motion refinement builds on the updated surface $\mathcal M^{t+1}$ and the long-range identity reference.
The long-range motion maps sample points on the segment-start surface directly to each frame through body skinning and non-rigid displacements~\cite{seqavatar}, and it is fitted using the segment-start appearance, the reconstructed surfaces, the per-frame motion, and reliable long-range 2D correspondences.
For the current frame pair, $\mathbf F^{\text{pre}}$ serves as a soft constraint on the long-range fit, and the resulting identity reference stays fixed during this refinement.
Minimizing $\mathcal E(\mathbf F)$ from $\mathbf F^{\text{pre}}$ yields the refined motion $\mathbf F^{t\to t+1}$.

The refined motion is then used to update the long-range motion and to inherit material coordinates.
The identity of the target frame takes the updated long-range identity reference as its main source, supplemented by the per-frame inheritance candidate $\mathcal T_{\mathbf F^{t\to t+1}}[\boldsymbol\iota^t]$; the inheritance source is selected using cues such as coverage and the observation-based identity predictions.
This determines $\boldsymbol\iota^{t+1}$ and completes the estimate of the state $\mathbf S^{t+1}$.
Historical geometry thus propagates along the preliminary motion, whereas material identity is carried forward by the refined motion.

Material-identity consistency regularization also acts over the whole segment: the output inter-frame motion is estimated on the final surfaces, which constrain its landing points, and is regularized toward a segment-level identity reference fused from the chained motion and the material-coordinate readouts across the segment (Appendix~\ref{sec:app_motion}).

Using this Alternating Sequential Optimization, we build the first large-scale real-world dataset of loose-garment surfaces with per-frame dense 3D motion from DNA-Rendering~\cite{cheng2023dna} and MVHumanNet~\cite{xiong2024mvhumannet}, at approximately 3~min/frame. The growing dataset contains per-frame meshes and motion for 600+ clips of about 50 frames each. A VLM-based script, validated on the virtual BEDLAM2 dataset~\cite{tesch2025bedlam2}, flags unreliable long-range tracks for manual review and clip removal. See the appendix for details and the supplement for a demo.

\providecommand{\pv}[1]{#1}%

\section{Experiments}\label{sec:experiments}

\subsection{Experimental Setup}\label{sec:exp_setup}

Dense pointwise ground truth (GT) over time is difficult to obtain from real captures.
We therefore use BEDLAM2~\cite{tesch2025bedlam2} for quantitative evaluation and ablation: its physically simulated garments preserve vertex identities across frames, providing GT for geometry, motion, and material correspondence.
We re-render \pv{12} test sequences covering tight-fitting and loose garments as synchronized 48-view videos at 6 fps.
We also use 10 real sequences from DNA-Rendering~\cite{cheng2023dna} and MVHumanNet~\cite{xiong2024mvhumannet} for qualitative evaluation only.

We measure geometry using Chamfer distance (CD), F-score at 5 mm, and normal angle error, the latter two after per-frame rigid alignment.
Adjacent-frame 3D motion is measured by end-point error (EPE), matching each predicted vertex to the closest point on the GT outer surface and including only vertices within 2 cm of it.
We measure long-range motion using \textbf{chain error}: all methods start from the same GT loose-garment points at frame 0 and follow their output motion or correspondence (DressFlow chains its adjacent-frame motion).
We remove the frame-0 offset and report a single median over all points and time steps across sequences, including occluded steps.
The same error evaluated through our material coordinates is the \textbf{long-range error} (LRE).

We compare with Dynamic 3DGS~\cite{luiten2024dynamic}, TrackerSplat~\cite{yin2025trackersplat}, AT-GS~\cite{chen2025atgs}, GauSTAR~\cite{zheng2025gaustar}, SeqAvatar~\cite{seqavatar}, MoAngelo~\cite{ebbed2026moangelo}, and DySurface~\cite{kim2026dysurface}, all of which output geometry and motion.
SeqAvatar's tracked points are snapped to its own mesh, and both DressFlow and SeqAvatar use estimated SMPL-X.
DressFlow runs on one NVIDIA A800 (80 GB) GPU; after one-time initialization, processing takes 3~min/frame.
Additional experimental details are provided in the appendix.
\subsection{Comparison with Existing Methods}\label{sec:exp_sota}

\paragraph{Quantitative results.}
Table~\ref{tab:sota} reports results on the BEDLAM2 test set: DressFlow has the best value in every column, and its LRE, read through its material coordinates, is also the lowest of all methods (Appendix~\ref{sec:app_full}).
Its LRE is \pv{31.1} mm, against \pv{65.3} mm for SeqAvatar.

\begin{table}[t]
\centering
\caption{Comparison with existing methods on the BEDLAM2 test set (\pv{12} sequences). CD is in units of $10^{-4}\,\mathrm{m}^2$, the normal angle error in degrees, and EPE and the chain error in mm.}
\vspace{-3mm}
\label{tab:sota}
\footnotesize
\setlength{\tabcolsep}{0pt}
\begin{tabular*}{\linewidth}{@{\extracolsep{\fill}}lccccr@{}}
\toprule
Method & CD$\downarrow$ & F@5mm$\uparrow$ & Normal$\downarrow$ & EPE$\downarrow$ & Chain$\downarrow$ \\
\midrule
D3DGS & \pv{43.6} & \pv{0.284} & \pv{39.0} & \pv{72.2} & \pv{207.0} \\
TrackerSplat & \pv{115} & \pv{0.236} & \pv{44.9} & \pv{98.3} & \pv{155.7} \\
AT-GS & \pv{5.49} & \pv{0.389} & \pv{24.7} & \pv{54.6} & \pv{163.7} \\
GauSTAR & \pv{72.4} & \pv{0.405} & \pv{29.3} & \pv{47.7} & \pv{125.8} \\
SeqAvatar & \pv{6.39} & \pv{0.419} & \pv{32.2} & \pv{41.6} & \pv{65.3} \\
MoAngelo & \pv{8.47} & \pv{0.527} & \pv{32.0} & \pv{71.5} & \pv{128.4} \\
DySurface & \pv{11.6} & \pv{0.220} & \pv{49.1} & \pv{48.5} & \pv{84.2} \\
\midrule
DressFlow & \textbf{2.72} & \textbf{0.667} & \textbf{18.5} & \textbf{14.73} & \textbf{37.1} \\
\bottomrule
\end{tabular*}
\end{table}

\paragraph{Qualitative results.}
In regions where the cloth moves substantially relative to the body, the trajectories of GauSTAR drift visibly and SeqAvatar also shows large errors, while the trajectories of DressFlow stay closest to the GT (Fig.~\ref{fig:sota_bedlam}).
On real data, DressFlow recovers complete surfaces and fine wrinkles, whereas the surfaces of the comparison methods are incomplete or lack detail (Fig.~\ref{fig:sota_recon}).
More sequences are shown in the supplementary video.

\subsection{Ablation Study}\label{sec:exp_abl}

Table~\ref{tab:abl} and Fig.~\ref{fig:abl} add the modules of DressFlow one by one; results of removing single modules are given in Appendix~\ref{sec:app_full_abl}.

\begin{table}[t]
\centering
\caption{Ablation on BEDLAM2 (12 sequences; every row uses the same data terms for its final motion; the indented rows add only one part of co-refinement to \textcircled{4}). CD in $10^{-4}\,\mathrm{m}^2$; EPE, chain error, and LRE in mm.}
\vspace{-3mm}
\label{tab:abl}
\small
\setlength{\tabcolsep}{0pt}
\begin{tabular*}{\linewidth}{@{\extracolsep{\fill}}lccccc@{}}
\toprule
Configuration & CD$\downarrow$ & F@5mm$\uparrow$ & EPE$\downarrow$ & Chain$\downarrow$ & LRE$\downarrow$ \\
\midrule
Init., no propagation & \pv{16.9} & \pv{0.186} & \multicolumn{3}{c}{---} \\
Init., with propagation & \pv{13.7} & \pv{0.264} & \multicolumn{3}{c}{---} \\
\midrule
\textcircled{2} + Geometry propagation & \pv{13.5} & \pv{0.263} & \pv{20.56} & \pv{82.7} & \pv{86.2} \\
\textcircled{3} + Detail features & \pv{2.68} & \pv{0.669} & \pv{14.84} & \pv{63.6} & \pv{68.5} \\
\textcircled{4} + Long-range identity & \pv{2.70} & \pv{0.669} & \pv{14.86} & \pv{63.4} & \pv{30.3} \\
\quad\begin{tabular}[t]{@{}l@{}}+ Co-refinement,\\ \ \ frame pair only\end{tabular} & \pv{2.72} & \pv{0.667} & \pv{14.35} & \pv{53.5} & \pv{31.1} \\
\quad\begin{tabular}[t]{@{}l@{}}+ Co-refinement,\\ \ \ segment only\end{tabular} & \pv{2.70} & \pv{0.669} & \pv{15.23} & \pv{44.7} & \pv{30.3} \\
\textcircled{5} \textbf{+ Co-refinement (full)} & \pv{2.72} & \pv{0.667} & \pv{14.73} & \pv{37.1} & \pv{31.1} \\
\bottomrule
\end{tabular*}
\vspace{-5mm}
\end{table}

\paragraph{Geometric structure propagation.}
Geometric structure propagation carries historical geometry along the motion to the next frame as a structural prior for the current reconstruction (Fig.~\ref{fig:abl}).
It helps most at the next-frame initialization. By the end of a frame's geometry optimization, the per-frame meshes with propagation remain more accurate and more stable across frames than those without; the gap narrows with the number of steps, and the injection network of the no-propagation control has also seen fewer frames (Appendix~\ref{sec:app_full_abl}).

\paragraph{Observation-driven detail features.}
Detail features let the current observations supply newly appearing wrinkles and are the main source of geometric accuracy, and they also lower the motion error (rows \textcircled{2} and \textcircled{3} of Table~\ref{tab:abl}); removing them from the full method degrades the geometry markedly (Appendix~\ref{sec:app_full_abl}).

\paragraph{Long-range identity.}
In rows \textcircled{2} and \textcircled{3}, material coordinates are only inherited frame by frame, so association errors accumulate at every step.
Row \textcircled{4} also passes them directly along the long-range motion, forming the long-range identity reference (Sec.~\ref{sec:propagation}): LRE drops from \pv{68.5} to \pv{30.3} mm while the motion is unchanged, as identity does not yet enter motion optimization.

\paragraph{Identity-guided 2D-3D co-refinement.}
Co-refinement then lets identity enter motion estimation: identity predictions filter 2D correspondences, and long-range identity constrains the 3D motion.
Applied to each frame pair or over the segment alone (indented rows), it lowers the chain error from \pv{63.4} to \pv{53.5} and \pv{44.7} mm; applied to both (row \textcircled{5}), it reaches \pv{37.1} mm, while geometry and the long-range error change very little (Appendix~\ref{sec:app_full_abl}).

Taken together, these results agree with transport consistency, under which geometry and motion constrain each other: historical geometry propagated along the motion provides a structural initialization for per-frame reconstruction; conversely, the motion should carry cloth points onto the next surface, and removing the geometry and appearance consistency terms that depend on the reconstructed surface from the final motion estimation worsens EPE by \pv{1.07} mm, on all \pv{12} test sequences, with a paired bootstrap interval over sequences that excludes zero (Appendix~\ref{sec:app_full_abl}); the motion should also keep material identity consistent, and adding identity guidance lowers the chain error.

\begin{figure}[t]
\centering
\includegraphics[width=\linewidth]{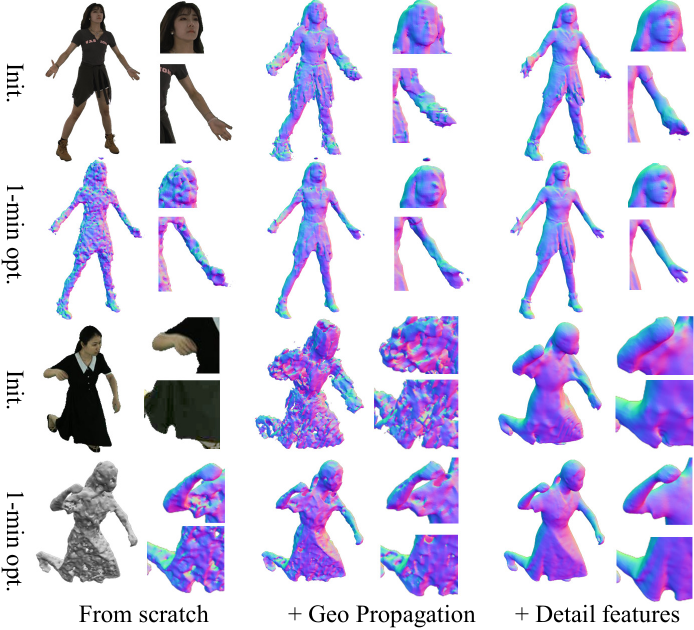}
\vspace{-7mm}
\caption{Qualitative ablation on two real sequences. Upper rows: input image (left) and next-frame initialization; lower rows: reconstruction after about 1 minute of optimization.}
\label{fig:abl}
\vspace{-5mm}
\end{figure}

\section{Conclusion}\label{sec:conclusion}

We presented DressFlow, which unifies garment geometry reconstruction and dense 3D motion estimation from multi-view videos through transport consistency.
Treating geometry and motion as two descriptions of the same deforming surface lets each support the other: the motion carries historical geometry and material identity to the next frame, and the identity carried on the reconstructed surface in turn constrains which cloth points the motion links.
DIA-SLAT integrates geometric priors, observed details, and persistent material identity, while identity-guided 2D--3D co-refinement improves cross-frame correspondence and motion coherence.
We also built a real-world garment geometry-motion dataset with detailed surfaces and dense cross-frame motion annotations.
Experiments demonstrate state-of-the-art performance in both geometry reconstruction and motion estimation.
The dataset continues to grow, and we expect it to provide real-motion supervision and evaluation for garment dynamics learning, cloth parameter estimation and simulation calibration, and surface tracking.

\section*{LLM Usage Statement}
We used Claude (Anthropic), a large language model, through an agentic coding assistant.
\emph{Code:} under the authors' direction, the LLM wrote and modified parts of the implementation, the experiment and evaluation scripts, and the scripts that render the figures and the supplementary video.
\emph{Figures:} the LLM assisted in the design of the figures.
\emph{Experiments and analysis:} the LLM launched and monitored experiments, compiled result tables, and proposed diagnoses, engineering choices and follow-up experiments, which the authors reviewed and decided on.
\emph{Writing:} the LLM drafted and revised parts of the text, including related work, from the authors' outlines and notes, and polished the wording.
The research problem, the core idea and the method design are the authors'.
The authors reviewed the code and the text, verified the reported numbers against the experiment records and every citation against its source, and take full responsibility for the content of this paper.

{
    \small
    \bibliographystyle{ieeenat_fullname}
    \bibliography{main}
}

\clearpage
\setcounter{dbltopnumber}{2}%
\maketitlesupplementary
\setcounter{section}{0}
\renewcommand{\thesection}{S\arabic{section}}
\renewcommand{\theHsection}{supp.\arabic{section}}
\setcounter{figure}{0}
\setcounter{table}{0}
\setcounter{equation}{0}
\renewcommand{\thetable}{S\arabic{table}}
\renewcommand{\thefigure}{S\arabic{figure}}
\renewcommand{\theequation}{S\arabic{equation}}
\renewcommand{\theHtable}{S.\arabic{table}}
\renewcommand{\theHfigure}{S.\arabic{figure}}
\renewcommand{\theHequation}{S.\arabic{equation}}
\renewcommand{\dblfloatpagefraction}{0.85}

\noindent This part adds what the main text could not fit: the dataset, more real-data results, and the run time (S1--S3), then further experiments and implementation details in Appendix~A, whose section numbers are the ones cited in the main text.

Tables and figures here are numbered S1, S2, \dots; plain numbers refer to the main text. Unless labelled otherwise, DressFlow is evaluated by chaining its output motion, as in Table~\mref{tab:sota}.

\section{Dataset}
\label{sec:supp_dataset}

\begin{itemize}
\item \textbf{Size.} 600+ clips of about 50 frames each, built on the multi-view videos of DNA-Rendering~\cite{cheng2023dna} and MVHumanNet~\cite{xiong2024mvhumannet}; the dataset is still growing.
\item \textbf{Screening.} Clips are screened by a script and by manual review: the script flags suspicious long-range tracks, and the review removes clips with mismatched or lost tracks (Appendix~\ref{sec:app_vlm}).
\item \textbf{Release.} For every clip, the per-frame meshes and the 3D motion of every vertex to the next frame. The derived data are released under the licences of the source datasets.
\item \textbf{Accuracy.} On the 12 BEDLAM2 test sequences, \pv{93}\% of the surface points land within 5\,cm of where the cloth really went after one step of the released motion; SeqAvatar, the next-best method in EPE, reaches \pv{88}\%, the other methods of Table~\ref{tab:lost} \pv{68}\% or less (Appendix~\ref{sec:app_vlm}).
\end{itemize}

\section{More Results on Real Data}
\label{sec:supp_real}

\begin{figure*}[!tp]
\centering
{\offinterlineskip
\includegraphics[width=0.93\textwidth]{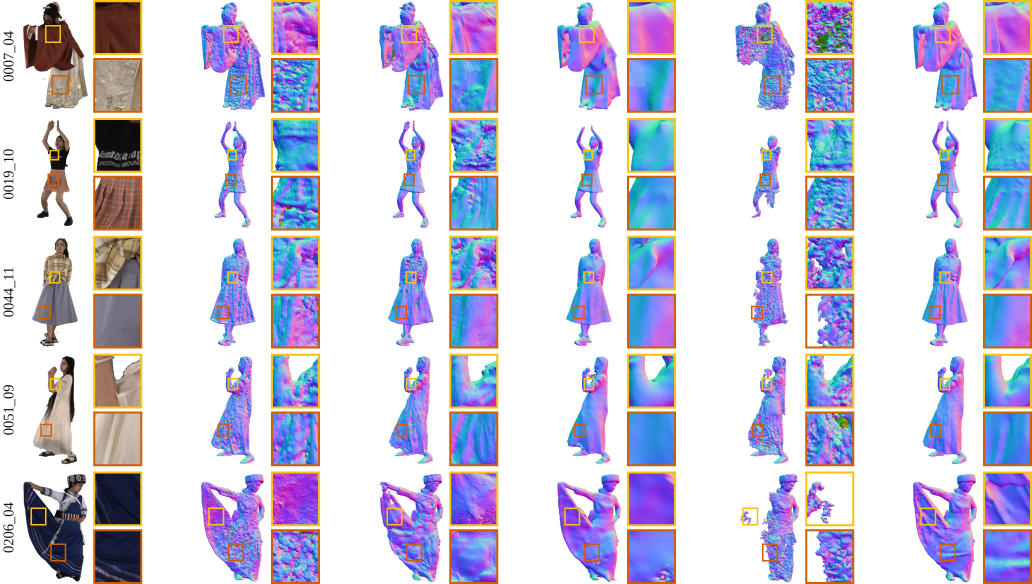}\par\vspace{0.83mm}
\includegraphics[width=0.93\textwidth]{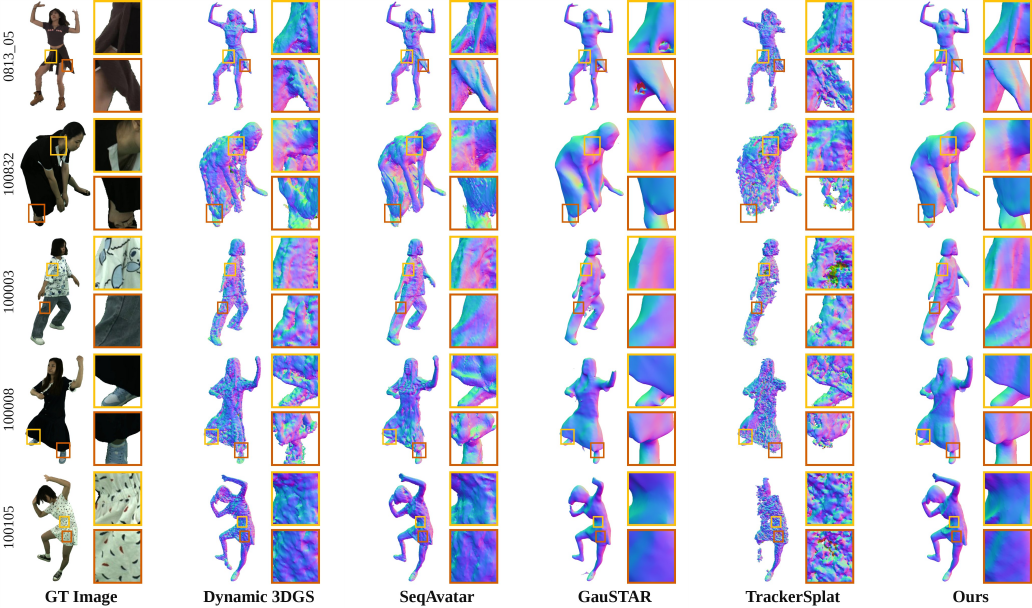}\par}
\caption{Reconstructions of Dynamic 3DGS, SeqAvatar, GauSTAR, TrackerSplat, and DressFlow (Ours) on the 10 real sequences, one sequence per row. All methods of a row are shown from the same input camera at the same frame (normal shading); boxed garment regions are enlarged to the right of each method. GT Image is the photograph of that camera.}
\label{fig:supp_real_geo}
\end{figure*}

\paragraph{Geometry.}
Fig.~\ref{fig:supp_real_geo} shows the reconstructions of the methods of Fig.~3 of the main paper on its 10 real sequences, with enlarged garment details.

\paragraph{Transported checkerboard.}
Real data have no ground truth for correspondence, so we make it visible: at frame 50 we define a 3D checkerboard (3\,cm bands along the vertical, $15^\circ$ sectors around the body axis), and each method colors every later surface point by where its own correspondence maps it at frame 50. If correspondence holds, the pattern moves with the cloth.

\begin{figure*}[t]
\centering
\includegraphics[width=\textwidth]{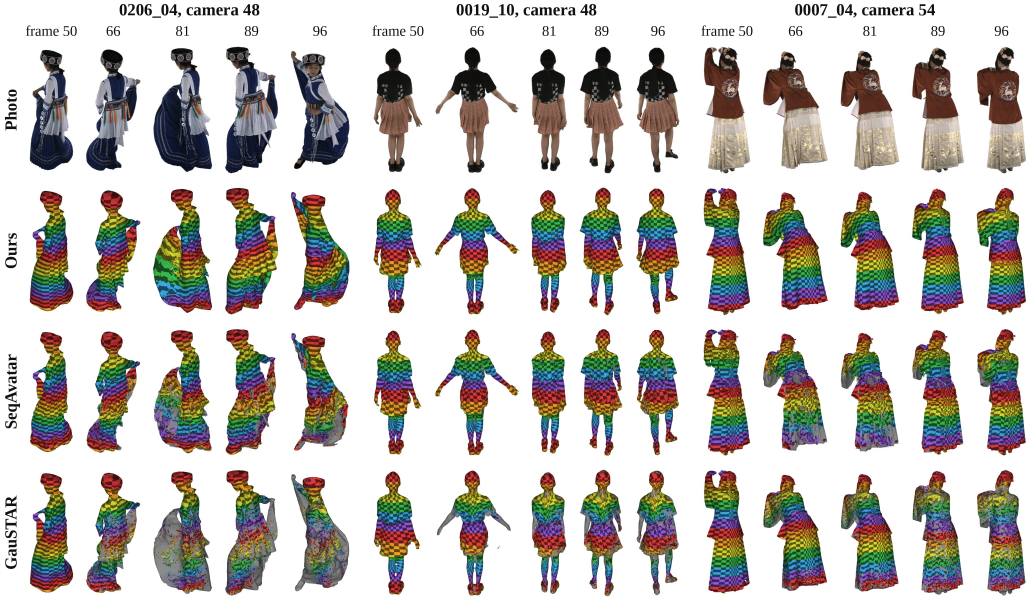}
\caption{Transported checkerboard on the evaluated meshes. One camera per sequence (0206\_04 and 0019\_10: camera 48; 0007\_04: camera 54); the columns are frames 50, 66, 81, 89, and 96. In each block, from the top: the photograph, Ours (DressFlow, material coordinates), SeqAvatar (fixed Gaussian indices), and GauSTAR (chained output motion). Grey: no correspondence.}
\label{fig:supp_checker}
\end{figure*}

On three loose garments (Fig.~\ref{fig:supp_checker}), the bands of DressFlow stay in order on most of the cloth. SeqAvatar shows grey patches and mixed colors on the swinging skirts of 0206\_04 and 0007\_04; GauSTAR turns mostly grey on the skirt of 0206\_04 from frame 66 on.

\begin{figure}[t]
\centering
\includegraphics[width=\linewidth]{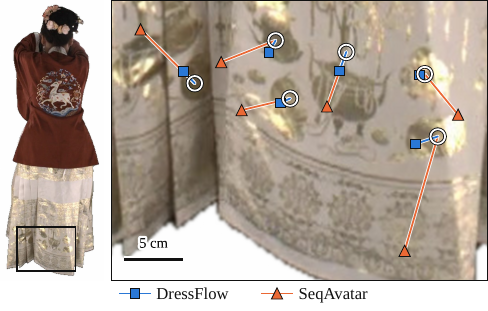}
\caption{The skirt of 0007\_04 at frame 74, during the bow, seen from one input camera. Rings: the landmarks triangulated at this frame (print elements marked by a vision-language model in two or three cameras). Markers: where DressFlow (chained output motion) and SeqAvatar carry each landmark from frame 50; a line joins each marker to its landmark and shows only the part of the offset visible in this view (the distances in the text are in 3D). Left: the whole person in this camera, with the enlarged region boxed. Scale bar: 5\,cm at the skirt.}
\label{fig:supp_landmarks}
\end{figure}

\paragraph{Landmarks on the skirt print.}
On the printed skirt of 0007\_04, a vision-language model marks landmarks on the print; DressFlow and SeqAvatar each carry them from frame 50 with their own correspondence (Fig.~\ref{fig:supp_landmarks}). During the deepest part of the bow, SeqAvatar's points are 7--9\,cm from their landmarks (median), DressFlow's about 2\,cm.

\section{Pipeline and Run Time}
\label{sec:supp_time}

Processing a clip takes \pv{2.85}\,min per frame on one NVIDIA A800, measured on the BEDLAM2 test sequences (Table~\ref{tab:supp_time}). Most of it, \pv{2.66}\,min, is the per-frame estimation: the segment-start frame and the alternating geometry and motion steps of Sec.~\mref{sec:optimization}.

As in the main paper (Sec.~\mref{sec:exp_setup}), this excludes preprocessing and initialization. Initialization, the voxel shell from the visual hull of the masks (Appendix~\ref{sec:app_geometry}), takes about \pv{1.5}\,min per sequence on a CPU.

\begin{table}[h]
\centering
\caption{Stages of processing one clip and their run time per frame (one NVIDIA A800). The total is the sum of the stages.}
\label{tab:supp_time}
\footnotesize
\setlength{\tabcolsep}{2pt}
\begin{tabular*}{\linewidth}{@{\extracolsep{\fill}}lr@{}}
\toprule
Stage & min / frame \\
\midrule
Per-frame estimation (Sec.~\mref{sec:optimization}) & \pv{2.66} \\
Mesh cleanup (Appendix~\ref{sec:app_geometry}) & \pv{0.037} \\
Output motion, data terms only (Appendix~\ref{sec:app_motion}) & \pv{0.061} \\
Output motion, identity term: targets (CPU) & \pv{0.036} \\
Output motion, identity term: estimation & \pv{0.060} \\
\midrule
Total & \pv{2.85} \\
\bottomrule
\end{tabular*}
\end{table}

\appendix
\section{Appendix: Additional Experiments and Implementation Details}\label{sec:appendix}

A.1--A.5 give method details, A.6 the evaluation protocol, A.7--A.9 the full comparison and ablation, and A.10 the accuracy of the released motion and the check of real clips. In short: on the 12 BEDLAM2 test sequences, the chain error of DressFlow on loose garments is \pv{37.1}\,mm against \pv{65.3}\,mm for the runner-up SeqAvatar, and its material coordinates reach \pv{31.1}\,mm (A.7).

\paragraph{Terms.}
\begin{itemize}
\item \textbf{Material coordinates}, or \emph{identity}: the segment-start position of a cloth point, carried on every vertex. The identity \emph{reference} and \emph{prediction} estimate it from the long-range motion model (A.1) and from image features (A.3).
\item \textbf{Segment}: the frames processed together; its first frame is the reference time $t_0$ of the material coordinates.
\item \textbf{Landing point}: where a vertex lands in the next frame under the motion.
\item \textbf{Per-frame and output motion}: the motion of the alternating optimization, and the motion re-estimated on the final meshes (A.2).
\item \textbf{Chain error and LRE}: the long-range error $e_t$ of A.6 on loose garments, with each method's own correspondence and DressFlow's chained output motion (chain error, used throughout), or with DressFlow's material coordinates looked up (LRE).
\end{itemize}

\subsection{Inheritance of Material Coordinates}\label{sec:app_inheritance}

DressFlow writes material coordinates in two ways (Sec.~\mref{sec:optimization}). \textbf{Per-frame inheritance} copies them from the landing points with consistent normals, weighted by inverse distance. The \textbf{long-range identity reference} comes from a long-range motion model: sample points on the segment-start surface, moved by SMPL-X~\cite{pavlakos2019expressive} skinning plus pose-conditioned displacements~\cite{seqavatar}, and fitted to the segment-start appearance, the reconstructed surfaces, the per-frame motion, and long-range 2D tracks on loose cloth (settings in Table~\ref{tab:hparams}).

Parts that move with the body are chosen at the first frame by voting over multi-view segmentations~\cite{khirodkar2024sapiens}, and hands are re-detected at every frame. The box gives the order in which the material coordinates $\boldsymbol\iota^{t+1}$ of every vertex are assigned; the LRE of Sec.~\mref{sec:exp_sota} and of Table~\mref{tab:abl} is computed from exactly these coordinates.

\begin{center}
\fbox{\begin{minipage}{0.94\linewidth}\small
\textbf{Assignment order} (later items override earlier ones)
\begin{enumerate}
\item Per-frame inheritance $\mathcal T_{\mathbf F}[\boldsymbol\iota^t]$.
\item Parts that move with the body: the segment-start position given by SMPL-X.
\item Where a long-range identity reference exists: that reference.
\item In loose regions: of items 1 and 3, the one closer to the identity prediction (A.3); a switch needs a clear margin.
\item Near reliable long-range 2D tracks: the segment-start positions of their sample points, for the current frame only.
\item Hands: the segment-start position given by SMPL-X.
\end{enumerate}
The identity prediction only chooses between items 1 and 3 and is never written.
\end{minipage}}
\end{center}

\subsection{Implementation Details and Additional Terms of the Motion Objective}\label{sec:app_motion}

\paragraph{Two kinds of motion.}
The \textbf{per-frame motion} $\mathbf F^{t\to t+1}$ is the refined motion of each frame pair (Secs.~\mref{sec:refinement} and~\mref{sec:optimization}); it carries the material coordinates. The \textbf{output motion} is re-estimated on the cleaned meshes once a segment is done, starting from the per-frame motion; EPE and the chain error of Table~\mref{tab:sota} use it.

\begin{itemize}
\item \textbf{Mask and kernel of $\mathcal L_\iota$.} A non-truncated heavy-tailed kernel; the mask $m$ requires a long-range reference and nearby landing points.
\item \textbf{Hands in $\mathcal L_\iota$.} For vertices classified as hand at the current frame, the reference is the segment-start position given by SMPL-X, set before refinement and fixed during it.
\item \textbf{Tangential slip.} A first-order tangential expansion at the landing points lets $\mathcal L_\iota$ sense tangential slip.
\item \textbf{Anchor term.} Once the identity predictor is ready, its predictions anchor the preliminary and the refined motion.
\item \textbf{Appearance term.} During refinement only, the appearance at a landing point must match that of the same cloth point at the segment start.
\item \textbf{Body-fit prior, smoothness, and local rigidity.} Standard regularization.
\item \textbf{Segment-level identity regularization (Sec.~\mref{sec:optimization}).} After a segment's meshes are cleaned (Appendix~\ref{sec:app_geometry}), the output motion of each frame pair is estimated from the per-frame motion, first with the data terms only (Table~\ref{tab:hparams}), then adding the identity term
\begin{equation}
\lambda\,\frac{1}{V}\sum_{\mathbf y}m(\mathbf y)\,\rho\big(\|\mathbf y+\mathbf F(\mathbf y)-\mathbf q(\mathbf y)\|\big)
\end{equation}
that pulls the landing point of each vertex toward a target $\mathbf q$ ($m$: vertices with a target; $V$: number of vertices; kernel and scale of $\mathcal L_\iota$).
\item \textbf{Its targets.} At the long-range sample points, the positions given by the material coordinates and by the chained motion are fused over the whole segment; the fused points deform the first-frame mesh into a reference, onto which each vertex is projected (with a clipped correction). This step changes neither the geometry nor the per-frame material coordinates.
\end{itemize}

\paragraph{What each row of Table~\mref{tab:abl} turns on.}
Table~\ref{tab:app_rows} lists the parts of each row; all rows estimate the output motion with the same data terms.

\begin{table}[h]
\centering
\caption{Parts turned on in each row of Table~\mref{tab:abl} (\checkmark = on). Long-range identity: the long-range motion model with its fit (including long-range 2D tracks and loose coverage) and the rules for parts that move with the body and for hands (Appendix~\ref{sec:app_inheritance}). In-loop guidance: $\chi$, the anchor term, $\mathcal L_\iota$, the appearance term, and the choice by identity prediction (item 4 of the box). Segment term: the identity term above. ``Frame pair only'' and ``Segment only'' add one of the two to row \textcircled{4}. In rows \textcircled{2} and \textcircled{3}, material coordinates are only inherited along the motion and do not enter the optimization.}
\label{tab:app_rows}
\scriptsize
\setlength{\tabcolsep}{2pt}
\begin{tabular*}{\linewidth}{@{\extracolsep{\fill}}lccccc@{}}
\toprule
Row & \shortstack{Propa-\\gation} & \shortstack{Detail\\features} & \shortstack{Long-range\\identity} & \shortstack{In-loop\\guidance} & \shortstack{Segment\\term} \\
\midrule
\textcircled{2} & \checkmark & & & & \\
\textcircled{3} & \checkmark & \checkmark & & & \\
\textcircled{4} & \checkmark & \checkmark & \checkmark & & \\
\quad Frame pair only & \checkmark & \checkmark & \checkmark & \checkmark & \\
\quad Segment only & \checkmark & \checkmark & \checkmark & & \checkmark \\
\textcircled{5} & \checkmark & \checkmark & \checkmark & \checkmark & \checkmark \\
\bottomrule
\end{tabular*}
\end{table}

\subsection{Identity Prediction and the Reliability Test}\label{sec:app_identity}

\begin{itemize}
\item \textbf{Identity predictor.} It predicts material coordinates from multi-view pre-trained image features and coordinates relative to SMPL-X; the reliability test and the anchor each use their own MLP. It is trained once after the first $T_0$ frames of a segment and then fixed.
\item \textbf{Reliability test $\chi$ (Sec.~\mref{sec:refinement}).} It runs three times per frame pair (start of the preliminary motion, midway, after the geometry update), with a neighborhood tolerance at the endpoint; the last result is written back. If either end has no identity prediction on a visible surface, the correspondence is left alone.
\end{itemize}

\subsection{Geometry and Mesh Cleanup}\label{sec:app_geometry}

\paragraph{Observation objective $\mathcal L_{\text{obs}}$.}
For the $C$ views of frame $s$, let $\hat I_c^s,\hat S_c^s,\hat N_c^s$ be the color, silhouette, and normal maps rendered from $\mathcal D_\theta(\mathcal Z)$, and $I_c^s,S_c^s,N_c^s$ the images, foreground masks, and estimated normal maps~\cite{khirodkar2024sapiens}. Then
\begin{equation}
\begin{aligned}
&\mathcal L_{\text{obs}}
\big(\mathcal D_\theta(\mathcal Z);I^s\big)
\\&=
\frac{1}{C}\sum_{c=1}^{C}
\Big[
\|\hat I_c^s-I_c^s\|_1
+
\lambda_{\text p}\,\mathrm{LPIPS}(\hat I_c^s,I_c^s)
\\&\quad+
\lambda_{\text m}\,\mathrm{BCE}(\hat S_c^s,S_c^s)
+
\lambda_{\text n}\,\ell_{\text n}(\hat N_c^s,N_c^s;S_c^s)
\Big]
+
\mathcal R,
\end{aligned}
\end{equation}
with the perceptual distance LPIPS~\cite{zhang2018unreasonable}, the binary cross-entropy BCE, the mean cosine distance $\ell_{\text n}$ between unit normals in the foreground, their weights $\lambda_{\text p},\lambda_{\text m},\lambda_{\text n}$, and the regularization $\mathcal R$.

\begin{itemize}
\item \textbf{Active voxels (initialization).} Geometry is decoded only on a shell of active voxels from the visual hull of the masks: a point is inside when at most one camera sees it outside its mask (dilated by the projected cell radius), and a voxel is active when any of its sub-cells at twice the resolution is inside. This is the initialization of Sec.~\ref{sec:supp_time}.
\item \textbf{Propagation operator $\mathcal W$.} The state is carried to the next frame by normalized linear forward splatting~\cite{niklaus2020softmax} of the vertices of $\mathcal M^t$ along the motion: each target voxel takes the latents and features at its source position (trilinear, scaled by a coverage confidence); voxels without a source start at zero.
\item \textbf{Solid constraint in unseen regions.} FlexiCubes grid points that almost no camera sees and that lie inside or right against SMPL-X should decode as solid (part of $\mathcal R$).
\item \textbf{Shifted decoding range.} The decoding box is shifted down by a few voxels from the estimated SMPL-X feet, so that the feet are not cut off.
\item \textbf{Injection network.} For later frames, its parameters are pulled toward those of the previous frame.
\item \textbf{Visibility cleanup.} After optimization, faces seen from fewer than 3 of 256 directions are removed, then components with fewer than 500 faces; only the output mesh changes.
\end{itemize}

\subsection{Segments and Settings}\label{sec:app_readout}

\begin{itemize}
\item \textbf{Segments.} Longer sequences are processed in segments (Sec.~\mref{sec:diaslat}); each BEDLAM2 test sequence is one segment.
\item \textbf{Material correspondence.} Within a segment, it is looked up in the material coordinates finalized frame by frame, without revisiting them; neither mesh cleanup nor the segment-level regularization rewrites them.
\item \textbf{Body model.} DressFlow uses estimated SMPL-X~\cite{pavlakos2019expressive,khirodkar2024sapiens}; SeqAvatar uses its native correspondence, snapped to its own mesh.
\end{itemize}

Table~\ref{tab:hparams} lists the weights and thresholds of the final configuration; all sequences share them except for the shift of the decoding box.

\begin{table*}[t]
\centering
\caption{Weights and thresholds of the final configuration, used for all BEDLAM2 results of DressFlow. $s$: a scale; $\sigma$: a Gaussian width; ``refined motion only'': the 50 motion-refinement steps of each frame pair. Material coordinates are positions at the segment start.}
\label{tab:hparams}
\scriptsize
\setlength{\tabcolsep}{4pt}
\begin{tabular}{@{}p{0.2\textwidth}p{0.77\textwidth}@{}}
\toprule
Item & Setting \\
\midrule
\multicolumn{2}{@{}l}{\textit{Representation and geometry (Secs.~\mref{sec:diaslat} and~\mref{sec:propagation})}} \\
Grid and decoding box & $64^3$ voxels in a 2.2\,m cube (3.44\,cm voxels); per sequence, the box is shifted down by $n\in\{1,\dots,5\}$ voxels so that the lowest estimated SMPL-X point lies at least 3\,cm above its floor \\
State and injection network & $\mathbf z^t_j\in\mathbb R^{8}$ and $\mathbf f^t_j\in\mathbb R^{4096}$ per voxel; $\theta$ is a 3-layer MLP (hidden width 512, LayerNorm, ReLU) whose last layer is initialized to zero \\
Steps & 1500 at the segment start; then per frame: preliminary motion 200, geometry 400, refined motion 50 \\
$\mathcal L_{\text{obs}}$ & L1 weight 1, $\lambda_{\text p}=1$ (VGG LPIPS), $\lambda_{\text m}=5$, $\lambda_{\text n}=2$; 4 random views per step, $8\times$ supersampling \\
$\mathcal R$ & FlexiCubes regularizer 1; solid constraint $100\cdot\mathrm{mean}\big(\max(0,s+5\,\mathrm{mm})\big)$ on the decoded SDF $s$ of grid points that fewer than 3 cameras see and that lie inside SMPL-X or within 3\,cm of it, updated every 25 steps \\
Optimizer & Adam with $\beta=(0.7,0.9)$; learning rate $10^{-3}$ for $(\mathbf z,\mathbf f)$ ($10^{-2}$ in the first 160 geometry steps of a frame and the first 1000 steps at the segment start) and $10^{-4}$ for $\theta$; $0.05\,(\theta-\theta^{t})$ is added to the gradient of $\theta$ to pull it toward the previous frame \\
\midrule
\multicolumn{2}{@{}l}{\textit{Motion (Sec.~\mref{sec:refinement})}} \\
Motion field & 3-layer MLP (hidden width 256) on the 768-d decoder features and a 6-frequency positional encoding of the voxel centers, learning rate $10^{-3}$; first fitted for 300 steps to the displacements triangulated from the 2D tracks (IRLS with a Cauchy scale of 3\,px) \\
$\mathcal E_{\text{data}}$ & 2D tracks: squared pixel residual $r$ weighted by $v\sqrt{c}/(1+r^2/s^2)$ with visibility $v$, confidence $c$, and $s=3$\,px; silhouette BCE 1 and normal term $1-\cos$ 10 (refined motion only); Laplacian smoothness $10^{7}$; local rigidity 10; body-fit prior 10 (vertices within 3\,cm of SMPL-X; Charbonnier with $s=2$\,cm on deviations beyond 3\,cm from the SMPL-X motion) \\
Anchor term & weight 10; 5000 vertices per step; the target landing point is a soft argmin over 16 candidates with widths 3\,cm (identity) and 6\,cm (position); Charbonnier with $s=2$\,cm \\
$\mathcal L_\iota$ & $\lambda=100$ (refined motion only); $\rho(e)=\log(1+e^2/s^2)$ with $s=3$\,cm; 20000 target points per step, each interpolated from its 8 nearest landing points with Gaussian weights ($\sigma=5$\,mm); $m=0$ where the nearest landing point is farther than 3\,cm \\
Appearance term & weight 20 (refined motion only); 20000 source points per step; colors interpolated from 16 neighbors ($\sigma=6$\,mm) \\
\midrule
\multicolumn{2}{@{}l}{\textit{Identity prediction and reliability test (Sec.~\mref{sec:refinement})}} \\
Predictor & DINOv2 ViT-L/14 with registers (last layer, averaged over 24 views), reduced to 64 dimensions by PCA, together with sinusoidally encoded coordinates relative to SMPL-X; two MLPs ($2\times256$, LayerNorm, ReLU) trained with a smooth L1 loss ($\beta=2$\,cm, test) and a Cauchy loss ($s=2$\,cm, anchor); trained once after $T_0=8$ frames with 4000 Adam steps (learning rate $10^{-3}$, batch 8192, 30000 points per frame) \\
$\chi$ & $\tau=10$\,cm in material coordinates; endpoint tolerance of $5\times5$ pixels; run at the start of the preliminary motion, at its step 100, and after the geometry update \\
\midrule
\multicolumn{2}{@{}l}{\textit{Long-range motion (Appendix~\ref{sec:app_inheritance})}} \\
Model & sample points on a 1\,cm voxel grid; skinning over the 16 nearest SMPL-X vertices with Gaussian weights ($\sigma=0.5\,d_{\min}+5$\,mm) and learnable offsets; non-rigid MLP ($4\times256$, 6 frequencies) conditioned on the SMPL-X pose and its changes over the last 1, 2, and 4 frames \\
Fit & 300 steps at the first update, 150 per later update, and 75 after refinement; each step uses the current frame pair, 2 random earlier pairs, 4000 sample points, and 3 cameras; Adam with learning rates $5\cdot10^{-4}$ (MLP), $5\cdot10^{-3}$ (offsets), and $2\cdot10^{-3}$ (colors) \\
Fit weights & point colors 2, reference patches 2 (1.5\,px), closeness to the reconstructed surface 1 (within 3\,cm), per-frame motion 0.5, local rigidity 1, displacement magnitude $3\cdot10^{-4}$, skinning offsets $10^{-3}$, long-range 2D tracks 1 (Cauchy with $s=2$\,cm, only for sample points more than 3\,cm from the body, reprojection RMS at most 3\,px), loose coverage 1 \\
Lookup & of the 8 nearest sample points, the first 4 within 2\,cm and with normals within $60^\circ$, inverse-distance weighted \\
\midrule
\multicolumn{2}{@{}l}{\textit{Inheritance (Appendix~\ref{sec:app_inheritance})}} \\
Per-frame inheritance & of the 8 nearest landing points, the first 4 with normals within $60^\circ$; otherwise the 4 nearest \\
Parts moving with the body & all Sapiens classes except the three clothing classes (skin, hair, hands, shoes, and socks); hands at each frame: within 2\,cm of the estimated SMPL-X surface, nearest face on a hand or wrist, normals within $60^\circ$ \\
Loose region & both candidate coordinates more than 3\,cm from the segment-start SMPL-X; ``clearly closer'' means closer by more than 2\,cm \\
Long-range 2D tracks & at least 2 track points within 1.5\,cm, with a reprojection RMS of at most 8\,px \\
\midrule
\multicolumn{2}{@{}l}{\textit{Mesh cleanup (Appendix~\ref{sec:app_geometry})}} \\
Cleanup & faces seen from fewer than 3 of 256 directions ($2048^2$ rasterization) are removed, then components with fewer than 500 faces \\
\midrule
\multicolumn{2}{@{}l}{\textit{Segment-level identity regularization (Appendix~\ref{sec:app_motion})}} \\
Data terms & 2D tracks 0.2 ($s=3$\,px), silhouette 1, normal 10, color 100, Chamfer $10^{4}$ ($10^4$ samples per mesh), Laplacian smoothness $10^{6}$, edge-length preservation 10 \\
Reference and targets & smoother weights 32 (chained motion), 1 (positions given by the material coordinates; $10^{-3}$ where none lies within 2\,cm), and $10^{4}$ (first frame), with a Kalman initialization and 2 smoothing passes; projection onto the reference mesh with normals within $60^\circ$ and distance below 3\,cm; correction clipped to 12\,mm; targets built twice \\
Identity term & $\lambda=100$, $s=3$\,cm; the estimation with the data terms alone and the one with the identity term each run 150 Adam steps per frame pair (learning rate $10^{-3}$, $\beta=(0.7,0.9)$) with 4 random views per step and $2\times$ supersampling \\
\bottomrule
\end{tabular}
\end{table*}

\subsection{Experimental Details}\label{sec:app_exp}

\paragraph{Synthetic data.}
Real multi-view data have no dense ground truth for correspondence, so we evaluate on BEDLAM2~\cite{tesch2025bedlam2}: its subjects, garments, and motions re-rendered as 48-view videos ($2048\times1500$, 6\,fps, every fifth frame of 30\,fps), with the ground truth (GT) of meshes, 3D motion, and material correspondence.

The test set has \pv{12} sequences of 51 frames (one has 50), with tight and loose garments.

At 6\,fps, the image motion per step is in the range of the public MVHumanNet data (Table~\ref{tab:framerate}). Long-range correspondence is evaluated on loose garments only.

\begin{table}[t]
\centering
\caption{Sampling rate and image motion per step: 2D track displacement on person pixels per step, in \% of the person's bounding-box height (median and p90 of each sequence; range over sequences). BEDLAM2: 8 of the 12 test sequences; MVHumanNet: 5 windows of 3 sequences; DNA-Rendering: the 6 sequences.}
\label{tab:framerate}
\footnotesize
\setlength{\tabcolsep}{3pt}
\begin{tabular*}{\linewidth}{@{\extracolsep{\fill}}lccc@{}}
\toprule
 & & \multicolumn{2}{c}{Image (\% of height)} \\
\cmidrule(lr){3-4}
Dataset & fps & Median & p90 \\
\midrule
BEDLAM2 (ours) & 6 & 0.8--6.7 & 3.9--12.9 \\
MVHumanNet & 5 & 0.6--8.7 & 3.2--21.3 \\
DNA-Rendering & 15 & 0.3--2.1 & 1.9--5.7 \\
\bottomrule
\end{tabular*}
\end{table}

\paragraph{Real data.}
6 sequences of DNA-Rendering~\cite{cheng2023dna} (0007\_04, 0019\_10, 0044\_11, 0051\_09, 0206\_04, 0813\_05) and 4 of MVHumanNet~\cite{xiong2024mvhumannet} (100832, 100003, 100008, 100105).

\paragraph{Metrics.}
\textbf{Geometry:} the Chamfer distance (CD, the sum of the mean squared distances in both directions), the F-score at 5\,mm (at 1\,cm in Table~\ref{tab:sota_full}), and the normal angle error; F@5mm and the normal angle after per-frame ICP to the GT, CD and F@1cm without.

\textbf{Motion:} the end-point error (EPE) of the 3D motion between adjacent frames. Its target is the closest GT outer-surface point of a predicted vertex, carried by the GT, so EPE includes the geometric offset; only non-hair predicted vertices within 2\,cm of the GT outer surface count (other protocols: Table~\ref{tab:lost}).

\paragraph{Long-range error.}
On each sequence, 4000 points are sampled by area on the GT outer surface of frame 0, the same for all methods; points on garment faces more than 3\,cm from the GT body are loose-garment points (decided by the GT alone). With $\mathbf X_t$ the position a method gives at step $t$ and $\mathbf G_t$ the GT position,
\begin{equation}
e_t=\big\|(\mathbf X_t-\mathbf X_0)-(\mathbf G_t-\mathbf G_0)\big\|,
\end{equation}
which removes the offset at frame 0. We pool $e_t$ over the loose-garment points, steps $1,\dots,k$, and sequences, and take one median ($k$: the last evaluated step of a sequence, the same for all methods). Every point counts at every step, occluded or not. Intervals: 95\% percentile intervals over 10000 paired resamplings of the sequences; differences are computed before rounding.

\paragraph{Correspondence of each method.}
Table~\ref{tab:app_corr} lists the correspondence with which each method is evaluated. The chain error of Table~\mref{tab:sota} uses it with DressFlow's chained output motion (\pv{37.1}\,mm). The LRE instead looks up DressFlow's material coordinates: at frame $t$, the surface point whose material coordinates are closest to those of the point at frame 0 (\pv{31.1}\,mm).

\begin{table}[t]
\centering
\caption{Correspondence with which each method is evaluated (chain error, Table~\ref{tab:sota_full}, Fig.~\ref{fig:app_steps}). Chained methods follow their adjacent-frame motion, snapped to the next-frame mesh at every step; fixed indices are snapped to the method's own mesh.}
\label{tab:app_corr}
\footnotesize
\setlength{\tabcolsep}{2pt}
\begin{tabular*}{\linewidth}{@{\extracolsep{\fill}}p{0.40\linewidth}p{0.57\linewidth}@{}}
\toprule
Method & Correspondence \\
\midrule
DressFlow & chained output motion (chain error, used throughout); material coordinates (LRE, where labelled) \\
SeqAvatar, Dynamic 3DGS, TrackerSplat & fixed Gaussian indices \\
DySurface & fixed vertex indices (equal to its chained motion) \\
GauSTAR, MoAngelo, AT-GS, V-DPM, Point4D, Any4D & chained output motion \\
MVTracker, MV-TAP & own long-range tracking from frame 0 (Table~\ref{tab:sota_full} only) \\
SMPL-X skinning & points attached to SMPL-X at frame 0 and moved with it \\
\bottomrule
\end{tabular*}
\end{table}

\paragraph{Comparison methods.}
Table~\ref{tab:sota_full} adds the motion-only methods MVTracker~\cite{rajivc2025multi}, MV-TAP~\cite{koo2026mvtap}, V-DPM~\cite{sucar2026vdpm}, Point4D~\cite{jeon2026point4d}, and Any4D~\cite{karhade2026any4d}, and an SMPL-X skinning baseline.

DressFlow and SeqAvatar use estimated SMPL-X; the data conversion of AT-GS, GauSTAR, MoAngelo, and DySurface uses the GT body to set the scene bounding box, which does not enter the model. SeqAvatar is trained for 25k steps with its official settings.

\paragraph{Implementation.}
PyTorch, with the pre-trained SLAT VAE and FlexiCubes decoder of TRELLIS~\cite{xiang2025trellis}, Track4World~\cite{lu2026track4world} (2D tracking), Sapiens~\cite{khirodkar2024sapiens} (segmentation, normals), and DINOv2~\cite{oquab2023dinov2} (identity features). Per frame: 200 steps of preliminary motion, 400 of geometry, 50 of refined motion; one NVIDIA A800 per run.

\paragraph{Notes on the main tables.}
In Table~\mref{tab:sota}, D3DGS is Dynamic 3DGS, and DressFlow is measured on the cleaned meshes with its output motion. Times in Table~\ref{tab:sota_full} are wall-clock (exclusive GPUs for Dynamic 3DGS, shared ones for the others), except DressFlow's, the sum of Table~\ref{tab:supp_time}.

The initialization block of Table~\mref{tab:abl} is the mesh at step 0 of a frame's geometry optimization, before any optimization of that frame (row \textcircled{3} configuration; 12 sequences, 12 frames each); it is not comparable with the full-pipeline block. Row \textcircled{1} (per-frame independent) has no motion and is not listed.

\subsection{Full Comparison Results}\label{sec:app_full}

Table~\ref{tab:sota_full} reports all methods and metrics. A body template alone cannot explain loose cloth: SMPL-X skinning has a long-range error of \pv{77.0}\,mm.

\paragraph{Long-range correspondence.}
In the chain error of Table~\mref{tab:sota}, DressFlow (\pv{37.1}\,mm) is \pv{28.2}\,mm below the runner-up SeqAvatar.

\begin{figure}[b]
\centering
\includegraphics[width=\linewidth]{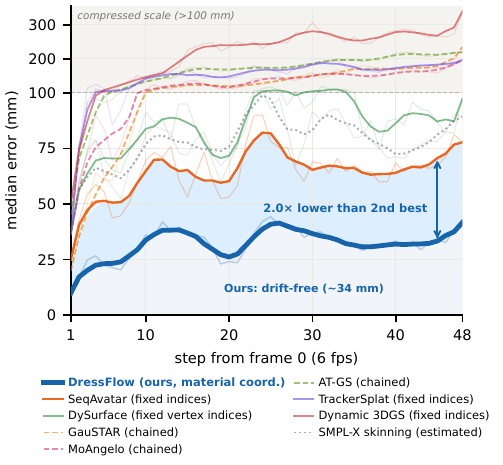}
\caption{Long-range error of loose-garment points at each step (median over the pooled sequences, log scale), with each method's own correspondence (Table~\ref{tab:app_corr}); DressFlow: material coordinates (LRE); SMPL-X skinning: estimated SMPL-X.}
\label{fig:app_steps}
\end{figure}

With each method's own correspondence (Table~\ref{tab:app_corr}), the material coordinates of DressFlow give \pv{31.1}\,mm, the lowest of all methods and \pv{34.1}\,mm below the fixed indices of SeqAvatar; in Fig.~\ref{fig:app_steps} they are the lowest at every step.

\paragraph{Single-step error.}
To separate the error from the large motion per step at 6\,fps, we restart the tracking at every frame (no snapping, no drift). The median single-step error of DressFlow is \pv{9.2}\,mm against \pv{21.0}\,mm for SeqAvatar, and the gap grows with the motion of the step (Table~\ref{tab:app_singlestep}).

\paragraph{EPE.}
Among the methods of Table~\mref{tab:sota}, DressFlow has the lowest EPE under all three protocols of Table~\ref{tab:lost}: masked, unmasked, and on the GT side.

\begin{table}[t]
\centering
\caption{Single-step error by the GT displacement of the step (loose-garment points, all frame pairs of the 12 sequences; pooled medians, mm). Difference: DressFlow minus SeqAvatar, 95\% interval from resampling the sequences.}
\label{tab:app_singlestep}
\footnotesize
\setlength{\tabcolsep}{2pt}
\begin{tabular*}{\linewidth}{@{\extracolsep{\fill}}lccc@{}}
\toprule
GT step & DressFlow & SeqAvatar & Difference [95\%] \\
\midrule
25--50 mm & \pv{7.5} & \pv{14.5} & \pv{$-7.1$} [\pv{$-12.0$}, \pv{$-3.2$}] \\
50--100 mm & \pv{9.0} & \pv{21.3} & \pv{$-12.3$} [\pv{$-18.9$}, \pv{$-6.5$}] \\
100--200 mm & \pv{11.9} & \pv{32.4} & \pv{$-20.5$} [\pv{$-32.6$}, \pv{$-11.2$}] \\
$>$200 mm & \pv{21.7} & \pv{49.9} & \pv{$-28.2$} [\pv{$-47.4$}, \pv{$-14.7$}] \\
\midrule
All steps & \pv{9.2} & \pv{21.0} & \pv{$-11.7$} [\pv{$-18.5$}, \pv{$-6.1$}] \\
\bottomrule
\end{tabular*}
\end{table}

\begin{table*}[t]
\centering
\caption{Full comparison on the BEDLAM2 test set (\pv{12} sequences). CD in $10^{-4}\,\mathrm{m}^2$. Long-range: pooled median error on loose-garment points with each method's own correspondence (Table~\ref{tab:app_corr}); DressFlow has two rows, the chained output motion used throughout and its material coordinates (LRE). Bold: best geometry, EPE, and long-range error. Times are wall-clock; $\dagger$: on a shared GPU; $\ddagger$: sum of the stages of Table~\ref{tab:supp_time}. GauSTAR is clipped in some frames of one sequence; without it, its CD is \pv{59.54} and its long-range error \pv{132.6}\,mm.}
\label{tab:sota_full}
{\footnotesize\setlength{\tabcolsep}{0pt}%
\begin{tabular*}{\textwidth}{@{\extracolsep{\fill}}lccccccc@{}}
\toprule
Method & CD $\downarrow$ & F@5mm $\uparrow$ & F@1cm $\uparrow$ & Normal ($^\circ$) $\downarrow$ & EPE (mm) $\downarrow$ & Long-range (mm) $\downarrow$ & min / frame \\
\midrule
\multicolumn{8}{l}{\textit{Dynamic reconstruction and tracking}} \\
Dynamic 3DGS~\cite{luiten2024dynamic} & \pv{43.64} & \pv{0.284} & \pv{0.552} & \pv{39.0} & \pv{72.2} & \pv{207.0} & \pv{1.14} \\
TrackerSplat~\cite{yin2025trackersplat} & \pv{115.14} & \pv{0.236} & \pv{0.433} & \pv{44.9} & \pv{98.3} & \pv{155.7} & \pv{0.83}$^\dagger$ \\
AT-GS~\cite{chen2025atgs} & \pv{5.49} & \pv{0.389} & \pv{0.753} & \pv{24.7} & \pv{54.6} & \pv{163.7} & \pv{0.73}$^\dagger$ \\
GauSTAR~\cite{zheng2025gaustar} & \pv{72.38} & \pv{0.405} & \pv{0.662} & \pv{29.3} & \pv{47.7} & \pv{125.8} & \pv{6.50}$^\dagger$ \\
SeqAvatar~\cite{seqavatar} & \pv{6.39} & \pv{0.419} & \pv{0.693} & \pv{32.2} & \pv{41.6} & \pv{65.3} & \pv{1.22}$^\dagger$ \\
MoAngelo~\cite{ebbed2026moangelo} & \pv{8.47} & \pv{0.527} & \pv{0.752} & \pv{32.0} & \pv{71.5} & \pv{128.4} & \pv{12.91}$^\dagger$ \\
DySurface~\cite{kim2026dysurface} & \pv{11.64} & \pv{0.220} & \pv{0.480} & \pv{49.1} & \pv{48.5} & \pv{84.2} & \pv{4.39}$^\dagger$ \\
\midrule
\multicolumn{8}{l}{\textit{Motion only (using our geometry)}} \\
MVTracker~\cite{rajivc2025multi} & --- & --- & --- & --- & \pv{43.8} & \pv{82.2} & \pv{0.18}$^\dagger$ \\
MV-TAP~\cite{koo2026mvtap} & --- & --- & --- & --- & \pv{51.5} & \pv{77.1} & \pv{0.17}$^\dagger$ \\
V-DPM~\cite{sucar2026vdpm} & --- & --- & --- & --- & \pv{58.2} & \pv{196.2} & \pv{0.20}$^\dagger$ \\
Point4D~\cite{jeon2026point4d} & --- & --- & --- & --- & \pv{88.5} & \pv{223.3} & \pv{1.24}$^\dagger$ \\
Any4D~\cite{karhade2026any4d} & --- & --- & --- & --- & \pv{72.7} & \pv{259.9} & \pv{0.04}$^\dagger$ \\
\midrule
\multicolumn{8}{l}{\textit{Body template baseline (no training)}} \\
SMPL-X skinning (estimated SMPL-X) & --- & --- & --- & --- & --- & \pv{77.0} & --- \\
\midrule
\textbf{DressFlow}, chained output motion (used throughout) & \pv{\textbf{2.72}} & \pv{\textbf{0.667}} & \pv{\textbf{0.863}} & \pv{\textbf{18.5}} & \pv{\textbf{14.7}} & \pv{\textbf{37.1}} & \pv{2.85}$^\ddagger$ \\%
\textbf{DressFlow}, material coordinates (LRE) & same & same & same & same & same & \pv{\textbf{31.1}} & same \\
\bottomrule
\end{tabular*}\par}
\par\smallskip{\footnotesize Motion-only methods take their depth and query points from meshes of an earlier DressFlow configuration that used ground-truth SMPL-X.\par}
\end{table*}

\subsection{Full Ablation Results}\label{sec:app_full_abl}

\paragraph{Removing single modules.}
Table~\ref{tab:app_remove} removes one module at a time from the final configuration. Without the observation-driven detail features, geometry degrades sharply (CD \pv{2.72} $\to$ \pv{13.47}, worse on all 12 sequences), and the motion worsens too. Without the long-range motion model, geometry changes very little, but LRE rises from \pv{31.1} to \pv{50.9}\,mm (worse on all 12 sequences).

\begin{table}[t]
\centering
\caption{Removing single modules from the final configuration (BEDLAM2, 12 sequences; CD in $10^{-4}\,\mathrm{m}^2$, EPE, chain error, and LRE in mm). Upper block: the full method; ``transport'': carrying the geometry latents and detail features along the motion (Sec.~\mref{sec:propagation}). Lower block: output motion with the data terms only (the ``frame pair only'' row of Table~\mref{tab:abl}); the row without the long-range model has no segment-level targets.}
\label{tab:app_remove}
\footnotesize
\setlength{\tabcolsep}{0pt}
\begin{tabular*}{\linewidth}{@{\extracolsep{\fill}}p{0.40\linewidth}ccccc@{}}
\toprule
Configuration & CD$\downarrow$ & F@5mm$\uparrow$ & EPE$\downarrow$ & Chain$\downarrow$ & LRE$\downarrow$ \\
\midrule
Full (row \textcircled{5} of Table~\mref{tab:abl}) & \pv{2.72} & \pv{0.667} & \pv{14.73} & \pv{37.1} & \pv{31.1} \\
$-$ transport of geometry latents and detail features ($\theta$ still carried) & \pv{3.05} & \pv{0.651} & \pv{15.06} & \pv{37.7} & \pv{31.4} \\
$-$ carrying the geometry state (latents, detail features, and $\theta$ restart every frame) & \pv{3.67} & \pv{0.615} & \pv{15.21} & \pv{37.5} & \pv{31.2} \\%
\midrule
Full, data terms only & \pv{2.72} & \pv{0.667} & \pv{14.35} & \pv{57.5} & \pv{31.1} \\
$-$ long-range motion model & \pv{2.67} & \pv{0.669} & \pv{14.66} & \pv{59.9} & \pv{50.9} \\
$-$ observation-driven detail features & \pv{13.47} & \pv{0.265} & \pv{19.93} & \pv{72.2} & \pv{42.4} \\
\bottomrule
\end{tabular*}
\end{table}

\paragraph{Carrying the geometry state.}
Carrying the geometry latents and detail features along the motion improves CD, F@5mm, and the normal angle on all 12 sequences, already before mesh cleanup; the surface also flickers less on all 12 sequences (flicker: the mean frame-to-frame change of its distance to GT-tracked points). Restarting the injection network $\theta$ as well raises CD to \pv{3.67} (Table~\ref{tab:app_remove}).

In the initialization block of Table~\mref{tab:abl}, the gain is largest at the start of a frame's optimization and narrows with the steps; there, the injection network of the control without propagation has also seen fewer frames.

\paragraph{Sources of the long-range reference.}
Table~\ref{tab:app_lr} compares long-range references by LRE: SeqAvatar's own correspondence gives \pv{65.3}\,mm, and DressFlow's material coordinates give \pv{31.1}\,mm. The two rows marked ``row \textcircled{4}'' are variants of row \textcircled{4} of Table~\mref{tab:abl} (\pv{30.3}\,mm): when DressFlow's long-range motion is fitted with the appearance and loose-coverage terms only, LRE rises to \pv{45.2}\,mm (worse on all 12 sequences); without the long-range 2D tracks, it rises to \pv{33.9}\,mm.

\begin{table}[t]
\centering
\caption{Sources of the long-range identity reference (BEDLAM2, 12 sequences, loose-garment points, LRE in mm). The two rows marked ``row \textcircled{4}'' are compared with row \textcircled{4} of Table~\mref{tab:abl} (\pv{30.3}\,mm).}
\label{tab:app_lr}
\footnotesize
\setlength{\tabcolsep}{2pt}
\begin{tabular*}{\linewidth}{@{\extracolsep{\fill}}p{0.80\linewidth}r@{}}
\toprule
Long-range reference & LRE$\downarrow$ \\
\midrule
SeqAvatar, own correspondence (fixed indices), for reference & \pv{65.3} \\
DressFlow's long-range motion fitted with appearance and loose-coverage terms only (row \textcircled{4}) & \pv{45.2} \\
DressFlow's long-range motion without the long-range 2D tracks (row \textcircled{4}) & \pv{33.9} \\
DressFlow's material coordinates & \pv{31.1} \\
\midrule
No long-range motion model (per-frame inheritance only) & \pv{50.9} \\
\bottomrule
\end{tabular*}
\end{table}

\paragraph{Long-range identity and co-refinement.}
Adding the long-range motion lowers LRE from \pv{68.5} to \pv{30.3}\,mm (rows \textcircled{3} and \textcircled{4} of Table~\mref{tab:abl}; row \textcircled{3} has none of the identity parts, whereas the \pv{50.9}\,mm of Table~\ref{tab:app_remove} removes only the long-range model from the final configuration).

Co-refinement then lowers the chain error by \pv{26.3}\,mm (row \textcircled{4} to \textcircled{5}, \pv{$[-43.7,-13.9]$}); geometry changes very little, and LRE stays within 1\,mm.

\paragraph{Reliability test $\chi$.}
Checked against GT 2D tracks after the geometry update, the correspondences that $\chi$ rejects are more often wrong (off by more than 4\,px) than the average correspondence, on every sequence: $\chi$ removes mostly wrong correspondences.

\paragraph{The reconstructed surface guides the motion.}
In the final motion estimation with the data terms only, removing the terms that use the reconstructed surface (Chamfer, normal, and color) raises EPE by \pv{1.07}\,mm (\pv{$[+0.77,+1.37]$}) and the GT-side EPE by \pv{0.81}\,mm, on all 12 sequences.

\begin{figure}[t]
\centering
\includegraphics[width=\linewidth]{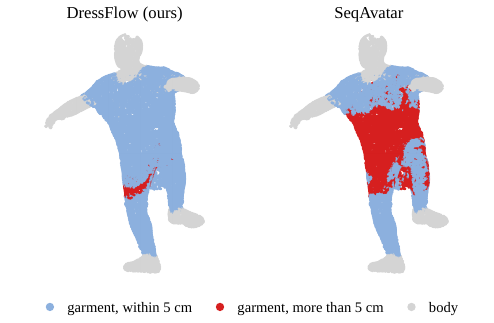}
\caption{One example frame step of one BEDLAM2 test sequence, picked where the difference is easy to see. Shown are the GT surface points of this step (GT-side protocol of Table~\ref{tab:lost}), seen from the front; a garment point is blue when the released motion of the method lands it within 5\,cm of where the cloth really went, and red when it does not.}
\label{fig:app_step5ex}
\end{figure}

\begin{figure*}[t]
\centering
\includegraphics[width=\textwidth]{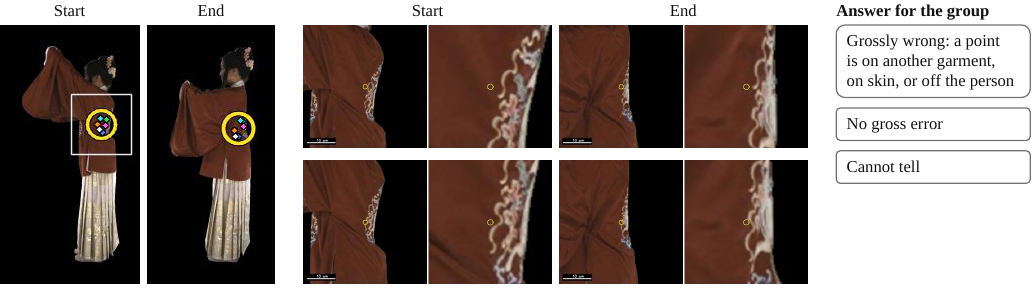}
\caption{One group of a real clip as the reviewer sees it (DNA-Rendering 0007\_04, camera 55). Left: where the group lies on the person at the start and at the end of the clip. Middle: for two of its six points, the views at the start and at the end (each a view of about 45\,cm with a 10\,cm bar and a 12\,cm close-up; the ring marks the point). Right: the three answers. Here the points stay on the same part of the jacket, next to its embroidered border.}
\label{fig:app_review}
\end{figure*}

\begin{figure*}[t]
\centering
\includegraphics[width=\textwidth]{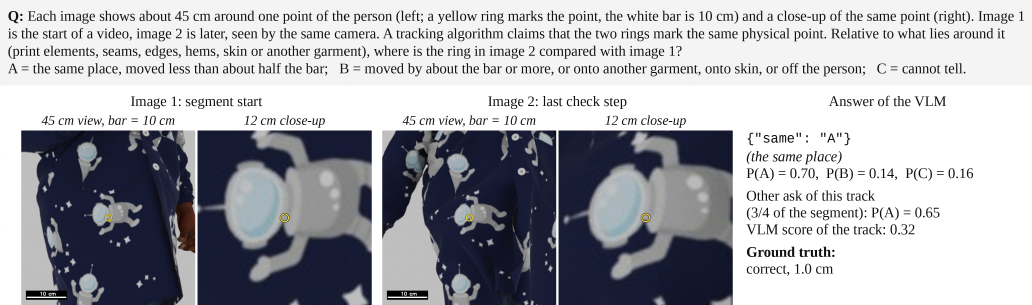}
\caption{One ask of the check on a BEDLAM2 tuning track (ground truth known): a correct track on a printed coat (1.0\,cm from the GT). The model sees only the question (shortened here) and two images from one camera, at the segment start and at a check step; each has a view of about 45\,cm with a white 10\,cm bar and a 12\,cm close-up, and a yellow ring marks the point. Shown: the answer probabilities, the other ask of the same track, and the VLM score of the track. The example was picked among confident answers for legibility.}
\label{fig:app_vlm}
\end{figure*}

\subsection{EPE Protocols}\label{sec:app_lost}

Besides the masked EPE of Table~\mref{tab:sota}, Table~\ref{tab:lost} gives two EPEs without the mask; DressFlow is the lowest under all three.

\begin{table}[t]
\centering
\caption{EPE under three protocols on the BEDLAM2 test set (\pv{12} sequences; all points; mm). Masked: as in Table~\mref{tab:sota}, non-hair predicted vertices within 2\,cm of the GT outer surface. All: all non-hair predicted vertices. GT-side: each GT outer-surface sample takes the motion of its closest predicted vertex, none discarded.}
\label{tab:lost}
\footnotesize
\setlength{\tabcolsep}{2pt}
\begin{tabular*}{\linewidth}{@{\extracolsep{\fill}}lccc@{}}
\toprule
Method & Masked & All & GT-side \\
\midrule
\textbf{DressFlow} & \pv{\textbf{14.7}} & \pv{\textbf{16.1}} & \pv{\textbf{17.0}} \\
SeqAvatar & \pv{41.6} & \pv{28.4} & \pv{24.0} \\
GauSTAR & \pv{47.7} & \pv{72.2} & \pv{66.6} \\
DySurface & \pv{48.5} & \pv{55.2} & \pv{56.6} \\
AT-GS & \pv{54.6} & \pv{56.2} & \pv{58.0} \\
MoAngelo & \pv{71.5} & \pv{74.8} & \pv{75.6} \\
Dynamic 3DGS & \pv{72.2} & \pv{79.7} & \pv{83.1} \\
TrackerSplat & \pv{98.3} & \pv{117.7} & \pv{129.0} \\
\bottomrule
\end{tabular*}
\end{table}

\subsection{Accuracy of the Released Motion and Check of Real Clips}\label{sec:app_vlm}

\paragraph{Metric.}
The release is the motion of every vertex to the next frame. A surface point counts as wrong in one frame step when this motion puts it more than 5\,cm from where the cloth really went (GT-side protocol of Table~\ref{tab:lost}, no point discarded).

\paragraph{Accuracy on BEDLAM2.}
Table~\ref{tab:app_step5} gives the result on the 12 BEDLAM2 test sequences: DressFlow keeps the most surface points within 5\,cm. Fig.~\ref{fig:app_step5ex} shows one example step.

\begin{table}[t]
\centering
\caption{One frame step of the released motion on the 12 BEDLAM2 test sequences (GT-side protocol of Table~\ref{tab:lost}): share of the surface points that land more than 5\,cm from where the cloth really went, and share within 5\,cm. Interval: 95\%, from resampling the sequences.}
\label{tab:app_step5}
\footnotesize
\setlength{\tabcolsep}{2pt}
\begin{tabular*}{\linewidth}{@{\extracolsep{\fill}}lcc@{}}
\toprule
Method & More than 5\,cm off & Within 5\,cm \\
\midrule
\textbf{DressFlow} & \pv{\textbf{6.7\%}} (\pv{4.1}--\pv{9.6}\%) & \pv{\textbf{93\%}} \\
SeqAvatar & \pv{12.4\%} & \pv{88\%} \\
Other methods of Table~\ref{tab:lost} & $\geq$\,\pv{32.5\%} & $\leq$\,\pv{68\%} \\
\bottomrule
\end{tabular*}
\end{table}

\paragraph{Manual check of real clips.}
Real clips have no ground truth, so every real clip is reviewed manually. In each clip, 10 groups of 6 nearby surface points are followed with the released motion from the start of the clip to its end. For each group, the reviewer compares the points at the start with the same points later in the clip and marks the group as grossly wrong when a point ends on another garment, on skin, or off the person; the other answers are no gross error and cannot tell (Fig.~\ref{fig:app_review}). A clip is removed when at least half of its groups are grossly wrong.

\paragraph{Script.}
A script flags suspicious tracks, so that the review looks at them first. A vision-language model (Qwen2.5-VL-32B-Instruct, run locally) compares each point at the start with the same point later in the clip (Fig.~\ref{fig:app_vlm}), and its answer is combined with three geometric self-consistency checks. The script was fixed on 7 BEDLAM2 sequences and then frozen; on 9 held-out BEDLAM2 sequences, it ranks the tracks that end far from where they should be above the others (AUC \pv{0.83}).

{\small

\end{document}